\documentclass{article}
\ifdefined\pdfminorversion\pdfminorversion=7\fi
\usepackage{microtype}
\usepackage[dvipsnames]{xcolor}
\usepackage{graphicx}
\usepackage{amsmath,amssymb}
\usepackage{booktabs}
\usepackage[bookmarks=true]{hyperref}

\usepackage[preprint]{icml2027}
\usepackage{placeins}
\usepackage{float}
\newcommand{\red}[1]{{\color{red}#1}}

\newcommand{\TODO}[1]{\textbf{\color{red}[TODO: #1]}}
\newcommand{\ScaleActPlannedPage}[2]{%
  \begin{figure*}[t]
    \centering
    #2
  \end{figure*}%
}
\newcommand{\ScaleActDataPage}{\ScaleActPlannedPage{3}{%
  \includegraphics[width=\textwidth]{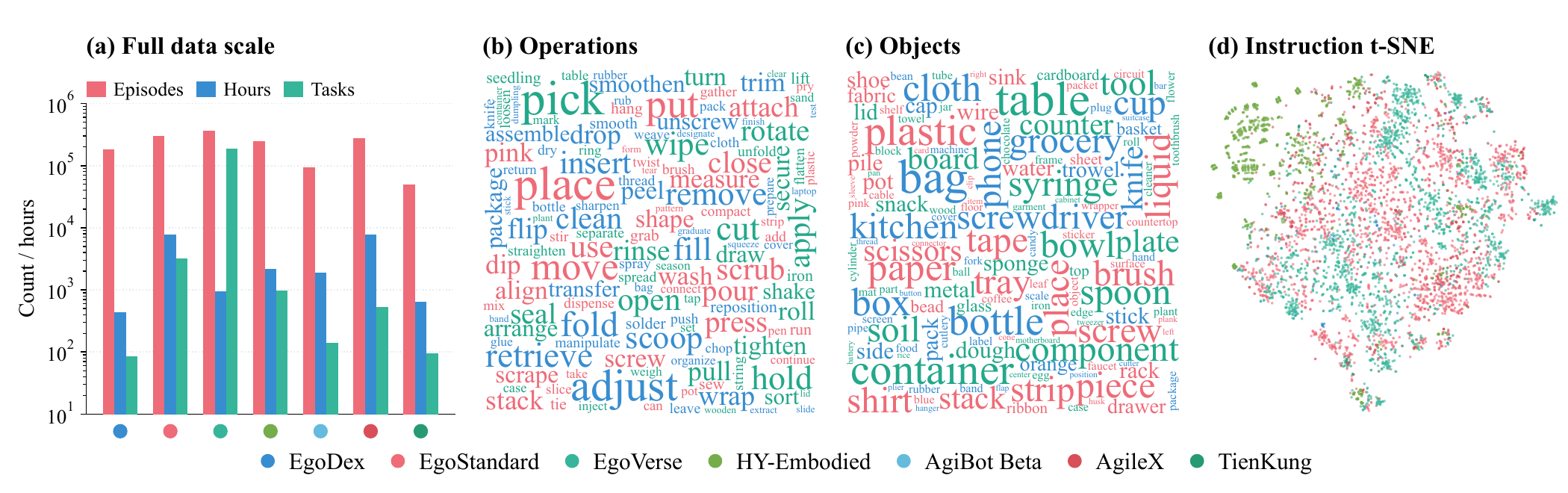}
  \captionsetup{hypcap=false}\captionof{figure}{\textbf{Scale and coverage of the full seven candidate datasets.} (a) Episode counts, hours, and task counts before selection. (b,c) Operation and object vocabularies. (d) t-SNE visualization of instruction embeddings.}\label{fig:data_overview_placeholder}
}}
\newcommand{\ScaleActQCPage}{\ScaleActPlannedPage{4}{%
  \includegraphics[width=\textwidth]{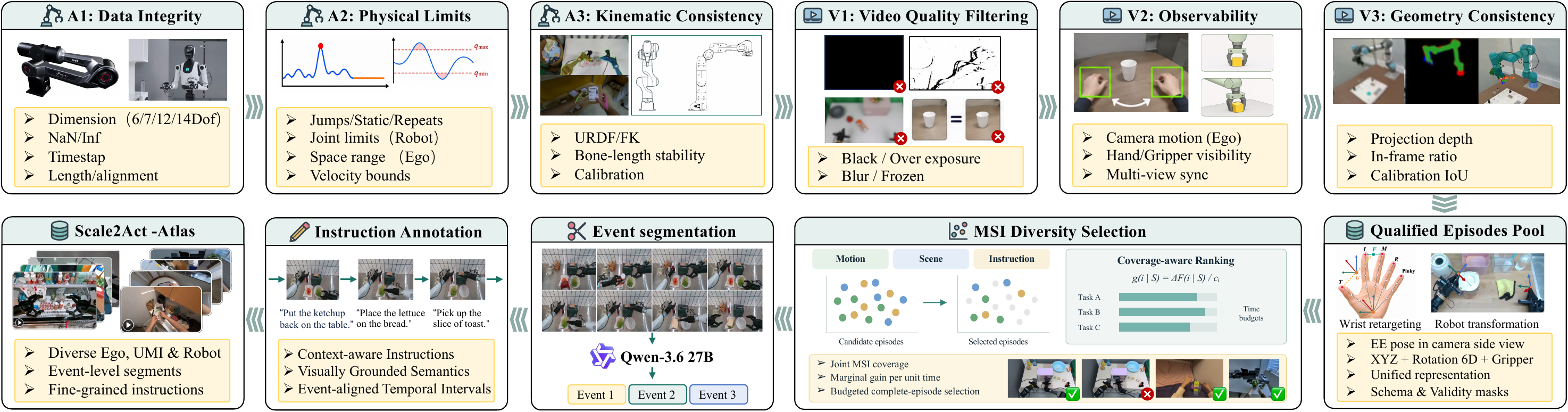}
  \captionsetup{hypcap=false}
  \captionof{figure}{\textbf{Overview of Scale2Act-Forge.} Source-specific action and video checks establish a qualified episode pool. The illustrated motion, scene, and instruction (MSI) selector retains complete episodes under source duration budgets. Depending on the training recipe, event segmentation and contextual instruction refinement provide event-level supervision for Scale2Act-Atlas.}
  \label{fig:quality_control}
}}

\newcommand{\ScaleActRealPage}{\ScaleActPlannedPage{8}{%
  \includegraphics[width=\textwidth]{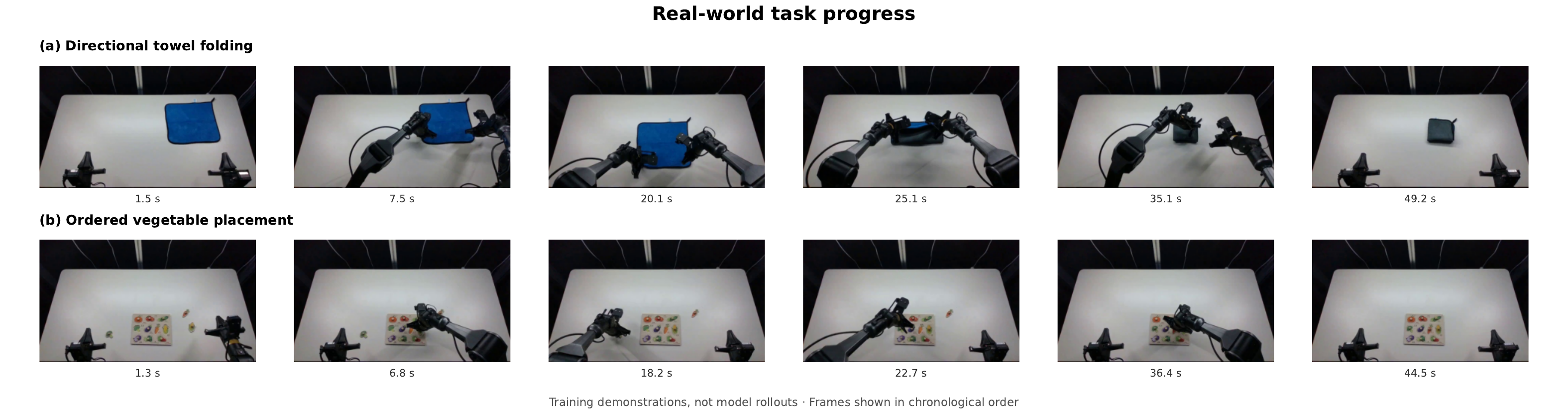}
  \captionsetup{hypcap=false}
  \captionof{figure}{Real-world task demonstrations used for post-training. Each row contains six selected head-camera frames: (a) directional towel folding and (b) ordered vegetable placement. Both rows follow the recorded episode chronology, with timestamps relative to episode start. All frames come from training demonstrations, not rollouts of the adapted policy.}
  \label{fig:real_world_tasks}
}}

\newcommand{\ScaleActArchitecturePage}{%
\begin{figure*}[t]
    \centering
    \includegraphics[width=\textwidth,trim=23bp 97bp 32bp 82bp,clip]{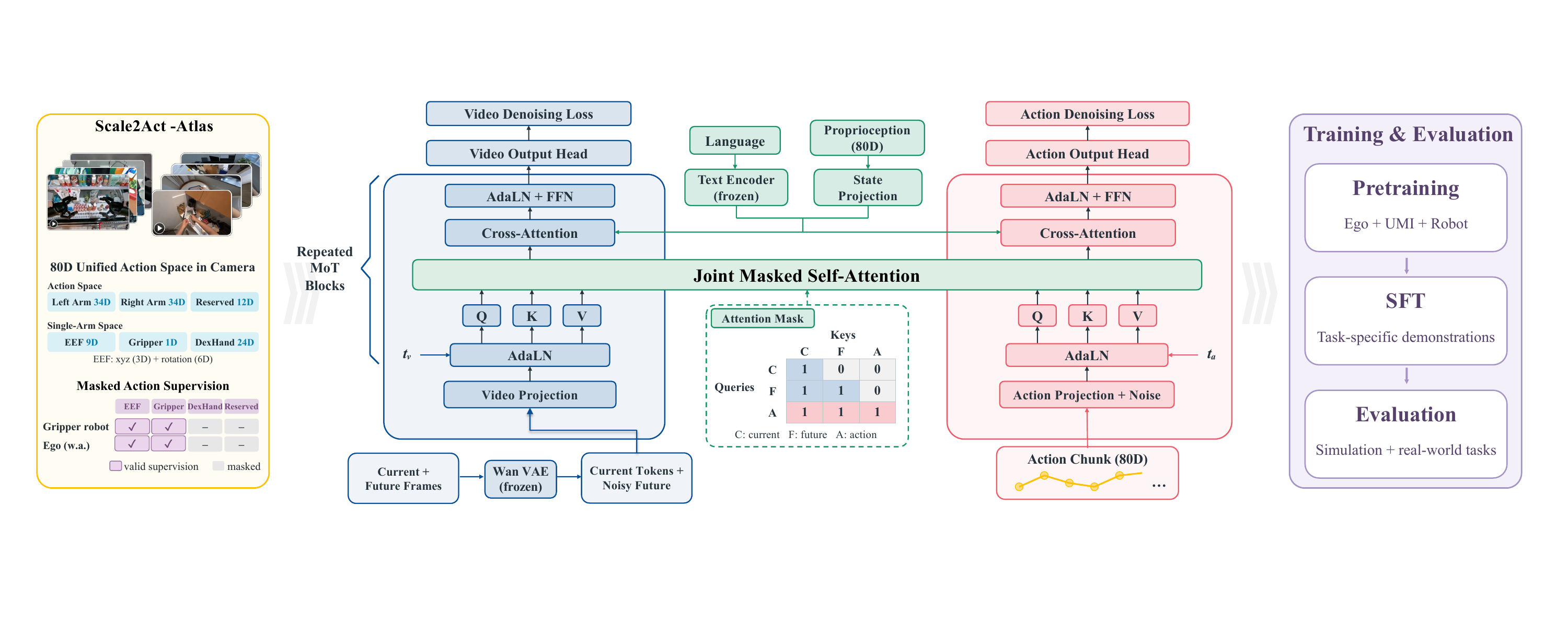}
    \caption{\textbf{Scale2Act model architecture.} Video and action experts interact through joint masked self-attention. Action tokens attend to video tokens, while video tokens do not attend to actions. Language and proprioception provide cross-attention conditions.}
    \label{fig:scale2act_architecture}
\end{figure*}%
}

\icmltitlerunning{Scale2Act: Exploring Efficient Embodied Pretraining Recipe with Egocentric and Robot Experience}

\begin{document}
\raggedbottom
\twocolumn[
\icmltitle{Scale2Act: Exploring Efficient Embodied Pretraining Recipe with Egocentric and Robot Experience}
\icmlsetsymbol{equal}{*}
\begin{icmlauthorlist}
\icmlauthor{Tinghao Wang}{equal,uestc,pku}
\icmlauthor{Yang Ding}{equal,beihang,pku}
\icmlauthor{Xiaobao Wei}{pku}
\end{icmlauthorlist}
\icmlaffiliation{uestc}{University of Electronic Science and Technology of China}
\icmlaffiliation{pku}{Peking University}
\icmlaffiliation{beihang}{Beihang University (Beijing University of Aeronautics and Astronautics)}
\icmlkeywords{Robot learning, egocentric data, data curation, world-action models}
\vskip 0.3in
% Preserve the existing full-width teaser above the abstract.
\begin{minipage}{\textwidth}
    \centering
    \includegraphics[width=\textwidth]{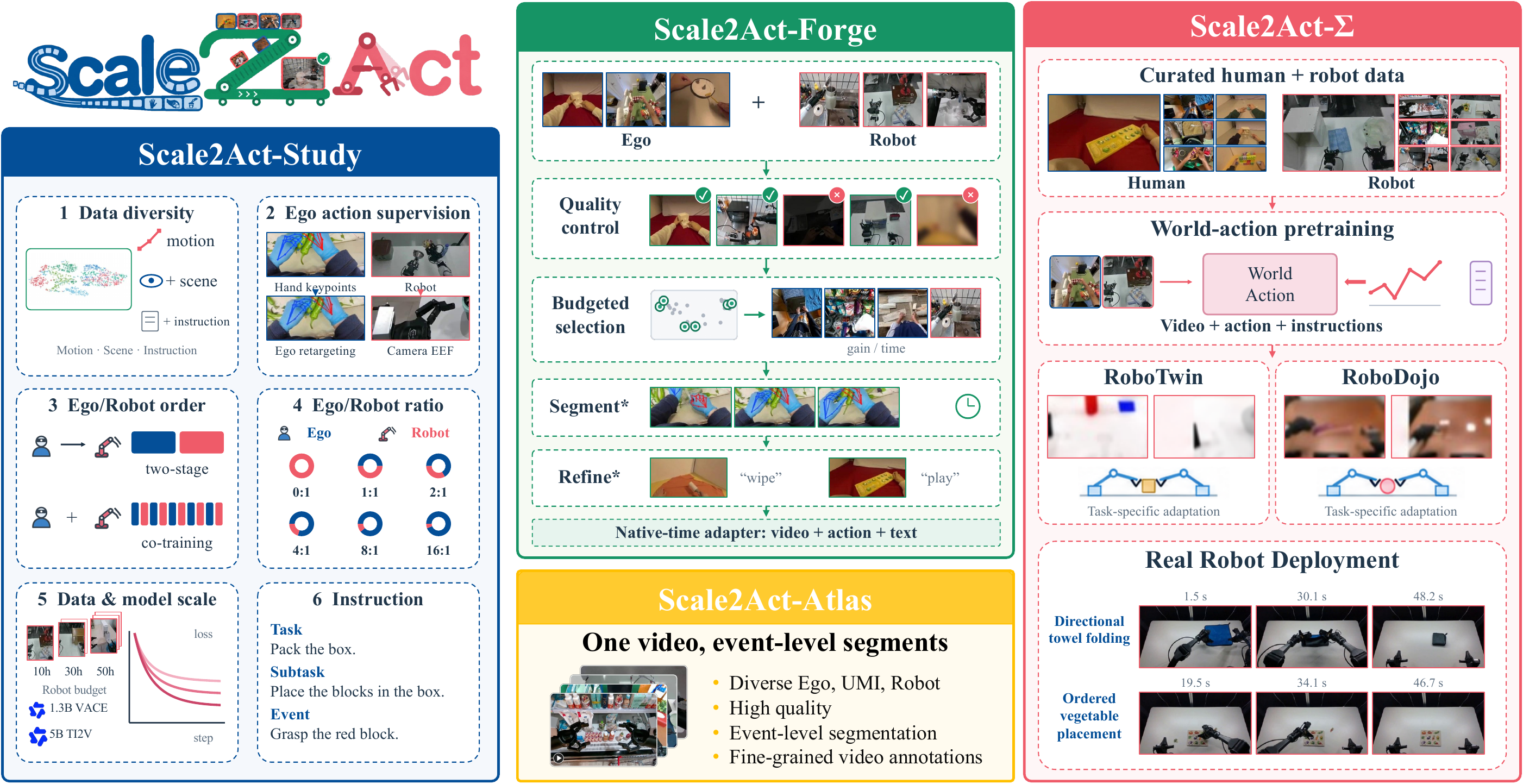}
    \par

    \captionsetup{hypcap=false}
    \captionof{figure}{\textbf{Overview of Scale2Act.} Controlled studies (Study) inform data curation (Forge), yielding curated datasets (Atlas) and a pretrained world-action model ($\Sigma$). The bottom panels illustrate event-level annotations and real-robot training demonstrations.}
    \label{fig:scale2act_teaser}
\end{minipage}
\vspace{6pt}

]
\printAffiliationsAndNotice{\icmlEqualContribution}
\ScaleActDataPage
\ScaleActArchitecturePage
% Third full-width top float: data curation overview on page four.
\ScaleActQCPage
\begin{abstract}
Egocentric human data offers a scalable source of manipulation experience for robot learning, yet how to integrate human experience with robot demonstrations for scalable embodied pretraining remains insufficiently explored. In Scale2Act, we conduct a series of experiments, collectively termed Scale2Act-Study, to systematically investigate data characteristics, the use of human experience, and pretraining strategies for efficient and scalable embodied learning. Building on these findings, we develop Scale2Act-Forge, a unified data curation pipeline that transforms human and robot experience into high-quality, diverse, and finely annotated datasets. With our pipeline, we transform publicly available egocentric human and robot demonstrations into Scale2Act-Atlas, a family of curated datasets ranging from \red{[A]} to \red{[B]} hours, covering diverse manipulation tasks with temporally aligned event annotations. Following the pretraining recipe established by Scale2Act-Study, we train Scale2Act-$\Sigma$ on \red{[N]} hours of data from Scale2Act-Atlas, achieving \red{[downstream performance results]} with \red{[data or training efficiency gains]}. We will release our code, model checkpoints, and curated datasets to support future research, hoping that these efforts will guide the efficient and scalable integration of human experience into embodied pretraining.
\end{abstract}

\section{Introduction}
\label{sec:intro}

Robot demonstrations provide manipulation experience and direct action supervision for embodied pretraining, but collecting diverse demonstrations across tasks and environments through teleoperation is difficult and costly. Egocentric human videos offer a scalable complementary source, capturing fine-grained object interactions across varied everyday settings, expanding the experience available beyond robot demonstrations, and showing promise for improving downstream robot performance~\cite{zheng2026egoscale,ma2026humanscale}.

Recent works have explored different ways of incorporating human experience into robot pretraining, from human-only pretraining followed by robot adaptation to joint human--robot training~\cite{ma2026humanscale,zheng2026egoscale,ma2026openhumanwam}. Further studies show that these benefits depend on data diversity, alignment, and available supervision~\cite{sun2026ego4wam,yuan2026egostudy}. In \textbf{Scale2Act}, we investigate three connected questions: \emph{(1) What criteria should be used to select egocentric and robot data for pretraining? (2) What supervision signals should egocentric data provide for pretraining? (3) How can egocentric and robot data be effectively integrated into pretraining?}

To answer these questions, we conduct \textbf{Scale2Act-Study}, a series of controlled experiments spanning data collection and curation, strategies for leveraging human experience, and the pretraining process. \red{[TODO: Briefly summarize the main experimental findings here.]} Building on these experimental findings, we develop \textbf{Scale2Act-Forge}, a unified pipeline for multistage quality control, diversity filtering based on motion, scene, and instruction coverage, and event level segmentation and annotation. To further evaluate the pretraining recipe, we train \textbf{Scale2Act-$\Sigma$}, a world-action model, on \red{[N]} hours of curated human and robot experience. Evaluations on RoboTwin and RoboDojo assess downstream policy performance, with matched-budget comparisons and scaling experiments examining pretraining data efficiency. Scale2Act-$\Sigma$ achieves \red{[downstream performance results]} with \red{[data or training efficiency gains]}. In the end, we introduce \textbf{Scale2Act-Atlas}, a family of curated datasets constructed with Forge from five public sources spanning egocentric human and robot demonstrations. Atlas provides datasets ranging from \red{[A]} to \red{[B]} hours, covering diverse manipulation tasks with temporally aligned event annotations.

Our main contributions are as follows:
\begin{itemize}
    \item We conduct Scale2Act-Study, a controlled empirical study of how data curation, the use of human experience, and pretraining strategies affect downstream robot performance across data and model scales.
    \item We develop Scale2Act-Forge, a unified data-curation pipeline combining source-specific quality control, diversity-aware filtering, and event level segmentation and annotation.
    \item We train Scale2Act-$\Sigma$ using the curated data and studied pretraining recipe, and evaluate its downstream policy performance and pretraining data efficiency.
    \item We construct Scale2Act-Atlas, a family of curated datasets spanning human and robot experience, with multiple data budgets and temporally aligned event annotations, and will release it to support reproducible pretraining research.
\end{itemize}

\section{Related Work}
\label{sec:related}

\paragraph{Learning from human experience.}
Egocentric data supports robot learning through action supervision and predictive dynamics. EgoScale transfers action-labeled human experience to dexterous manipulation~\cite{zheng2026egoscale}, while DreamDojo learns action-conditioned world dynamics using latent actions inferred from human videos~\cite{gao2026dreamdojo}. HumanScale compares human and robot pretraining under matched data budgets~\cite{ma2026humanscale}. To improve transfer, SiMDex retrieves human action segments similar to robot demonstrations for VLA post-training~\cite{lin2026simdex}, and SWAM studies language annotation and action supervision for cross-modal alignment in world-action models~\cite{zhou2026swam}. These approaches inform our investigation of how egocentric experience and its supervision support robot pretraining.

\paragraph{Pretraining recipes and scaling.}
Re-Mix optimizes sampling weights across robot data domains for imitation learning~\cite{hejna2024remix}. For egocentric data, Motus2 progresses from monocular to stereo pretraining before robot-domain adaptation~\cite{bi2026motus2}, while Open-HumanWAM studies data scaling and joint human--robot pretraining with visual goal conditioning~\cite{ma2026openhumanwam}. Dyna-2 scales human-video pretraining beyond one million hours and reports gains in unseen-robot prediction and post-trained robot performance~\cite{dynarobotics2026dyna2}. Complementary controlled studies examine alignment, diversity, and supervision in Ego4WAM~\cite{sun2026ego4wam}, and data processing and scaling across VLAs and WAMs in EgoStudy~\cite{yuan2026egostudy}. Scale2Act connects these data and training choices through controlled experiments, a unified curation pipeline, and evaluations across data and model scales.

\section{Scale2Act-Study: Controlled Studies of Pretraining Recipes}
\label{sec:pilot}

To explore efficient and scalable pretraining recipes using egocentric and robot data, we conduct \textbf{Scale2Act-Study}, a series of controlled experiments examining \red{[TODO: Summarize the main aspects investigated below to introduce and organize the following studies.]}.

\subsection{Setup and evaluation protocol}

The diversity comparisons use a shared candidate pool, declared source budgets, model architecture, and downstream adaptation and evaluation protocol. We report sampling stride, action representation, training windows, and optimization steps so that changes in exposure are not attributed to diversity alone. Supervision comparisons use the same underlying episodes wherever possible. Pipeline choices should be selected on development tasks or validation data, with any overlap with the final evaluation explicitly reported. \TODO{Specify pilot datasets, budgets, checkpoints, development tasks, seeds, and evaluation protocol.}

\subsection{What criteria should be used to select egocentric and robot data for pretraining?}
\label{sec:pilot_diversity}

We investigate data selection criteria based on motion dynamics, visual scenes, and language instructions. We compare four selection recipes that account for these aspects under a fixed duration budget. \textbf{M} organizes selection around motion categories and balances their selected durations. \textbf{MS} incorporates visual scene features and ranks episodes by their joint scene--motion coverage gain per unit duration. \textbf{MSI$^{\dagger}$} and \textbf{MSI} incorporate instruction features alongside motion and scene features, using task-normalized and absolute episode durations, respectively, to weight coverage gains. For each recipe, we select 350 hours of egocentric data and 250 hours of robot data for sequential egocentric-to-robot pretraining. Section~\ref{sec:data_selection} provides the selection objectives and scheduling details.

\noindent\begin{minipage}{\columnwidth}
    \centering
    \includegraphics[width=\linewidth]{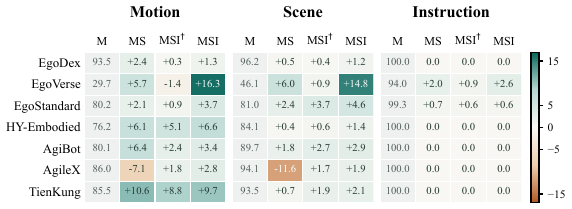}
    \captionsetup{hypcap=false}\captionof{figure}{\textbf{Motion, scene, and instruction-feature coverage.} Gray cells show M coverage (\%); colored cells show changes from M in percentage points, using a shared color scale.}
    \label{fig:scene_position_coverage}
\end{minipage}

We first examine the motion, scene, and instruction-feature coverage of the selected data (Figure~\ref{fig:scene_position_coverage}). Motion coverage combines position, translation speed, orientation, and rotation speed with weights 0.5/0.2/0.2/0.1. Motion and scene coverage use task-local feature matching, whereas instruction coverage uses source-wide semantic and lexical features, with opaque task IDs for AgiBot. The reference pool includes selected episodes, and selected hours differ across some snapshots (Table~\ref{tab:coverage_snapshot_hours}).

MSI improves both motion and scene coverage over M in all seven source snapshots. MS has source-dependent changes, including lower motion and scene coverage for AgileX. Instruction-feature coverage is close to saturation in most sources, with larger differences in EgoVerse. These fixed-population diagnostics do not isolate the effect of a feature or establish downstream policy gains.

\noindent\begin{minipage}{\columnwidth}
    \centering
    \captionsetup{hypcap=false}\captionof{table}{\textbf{Downstream policy success of selection recipes.} SR denotes success rate (\%); C2C and C2R each use 2,500 trials. Bold marks the best result for each setting. $\dagger$ denotes task-normalized duration costs; unmarked MSI uses absolute duration.}
    \label{tab:pilot_diversity}
    \footnotesize
    \setlength{\tabcolsep}{2.4pt}
    \renewcommand{\arraystretch}{1.1}
    \begin{tabular}{@{}lrrrrrrrr@{}}
        \toprule
        & \multicolumn{2}{c}{M} & \multicolumn{2}{c}{MS} & \multicolumn{2}{c}{MSI$^{\dagger}$} & \multicolumn{2}{c}{MSI} \\
        \cmidrule(lr){2-3}\cmidrule(lr){4-5}\cmidrule(lr){6-7}\cmidrule(l){8-9}
        & C2C & C2R & C2C & C2R & C2C & C2R & C2C & C2R \\
        \midrule
        SR $\uparrow$ & 85.36 & 31.08 & 85.24 & 33.24 & 86.16 & 34.00 & \textbf{86.56} & \textbf{34.04} \\
        \bottomrule
    \end{tabular}
\end{minipage}

We next evaluate how the four selection recipes affect downstream policy performance. Table~\ref{tab:pilot_diversity} reports Clean-to-Clean (C2C) and Clean-to-Randomized (C2R) success rates. MS improves C2R over M by 2.16 percentage points, while C2C decreases by 0.12 points. MSI attains the highest reported success rates: 86.56\% C2C and 34.04\% C2R, exceeding M by 1.20 and 2.96 points. Its C2R advantage over MSI$^{\dagger}$ is only 0.04 points; repeated-seed variability remains unquantified.

Appendix~\ref{sec:diversity_validation} reports the full validation losses and success rates, including checkpoint details. Validation-loss rankings differ from downstream success rankings.

\subsection{What supervision signals should egocentric data provide for pretraining?}
\label{sec:ego_action}

We evaluate two action-design choices through downstream policy success: using Ego-action supervision and expressing Ego and Robot end-effector actions in a common camera-coordinate convention. The recipes use the v3 population of 100 hours of Ego data and 20 hours of Robot data, with sampling stride 1. We vary the Ego-action weight $\lambda_E\in\{0,0.1,0.5,1\}$ using
\begingroup
\setlength{\abovedisplayskip}{6pt}
\setlength{\belowdisplayskip}{6pt}
\setlength{\abovedisplayshortskip}{3pt}
\setlength{\belowdisplayshortskip}{3pt}
\begin{equation}
\mathcal{L}_E=\mathcal{L}_{\mathrm{video}}+\lambda_E\mathcal{L}_{\mathrm{action}},
\label{eq:ego_action_objective}
\end{equation}
\endgroup
while the Robot-stage action weight remains 1. Table~\ref{tab:ego_action_weights} compares Ego-action weights in Camera coordinates, including sequential $E\!\rightarrow\!R$ and joint $E\!+\!R$ recipes. Table~\ref{tab:action_coordinates} compares Base and Camera coordinates at $\lambda_E=0$. After RoboTwin SFT, each policy is evaluated on 50 tasks with 50 episodes per task in each of the Clean and Randomized settings.

\paragraph{Ego-action supervision improves downstream success.}
Within the sequential Camera recipes, $\lambda_E=0.1$ improves Clean success by 2.00 percentage points and Randomized success by 3.20 points over the zero-weight baseline. A weight of 1 also improves both scores, by 0.88 and 3.56 points, respectively. Thus, using available Ego-action labels can benefit transfer to robot policies. The benefit depends on the recipe: 0.5 remains close to baseline, and the highest Clean and Randomized scores occur at different weights. These observations support retaining Ego-action supervision, while leaving the optimal weight unresolved.

\begin{table}[H]
\centering
\footnotesize
\setlength{\tabcolsep}{3pt}
\caption{Ego-action supervision and downstream success in Camera coordinates. All rows use $E\!\rightarrow\!R$ except the final two joint-training rows. Each evaluation column uses 2,500 trials (50 tasks $\times$ 50 trials); parentheses give successes. Bold marks the highest observed success per column.}
\label{tab:ego_action_weights}
\begin{tabular}{@{}lccc@{}}
\toprule
Training order & $\lambda_E$ & Clean (\%) $\uparrow$ & Randomized (\%) $\uparrow$ \\
\midrule
$E\!\rightarrow\!R$ & 0 & 86.20 (2,155) & 28.04 (701) \\
$E\!\rightarrow\!R$ & 0.1 & \textbf{88.20} (2,205) & 31.24 (781) \\
$E\!\rightarrow\!R$ & 0.5 & 86.12 (2,153) & 28.32 (708) \\
$E\!\rightarrow\!R$ & 1.0 & 87.08 (2,177) & \textbf{31.60} (790) \\
\midrule
% Source: Feishu wiki EkAswWXyXiECd0kuawHcOElvnRf, selected experiment, revision 342.
% Joint lambda_E=0.1: pretrain job-xhercftk7es1; Clean job-5ydzeq0v9dv5;
% Randomized job-o8ky9gczlzb9. Counts: 2159/2500 and 734/2500.
$E\!+\!R$ & 0.1 & 86.36 (2,159) & 29.36 (734) \\
$E\!+\!R$ & 0.5 & 87.12 (2,178) & 28.84 (721) \\
\bottomrule
\end{tabular}
\end{table}

\begin{figure}[H]
    \centering
    \includegraphics[width=0.497\linewidth]{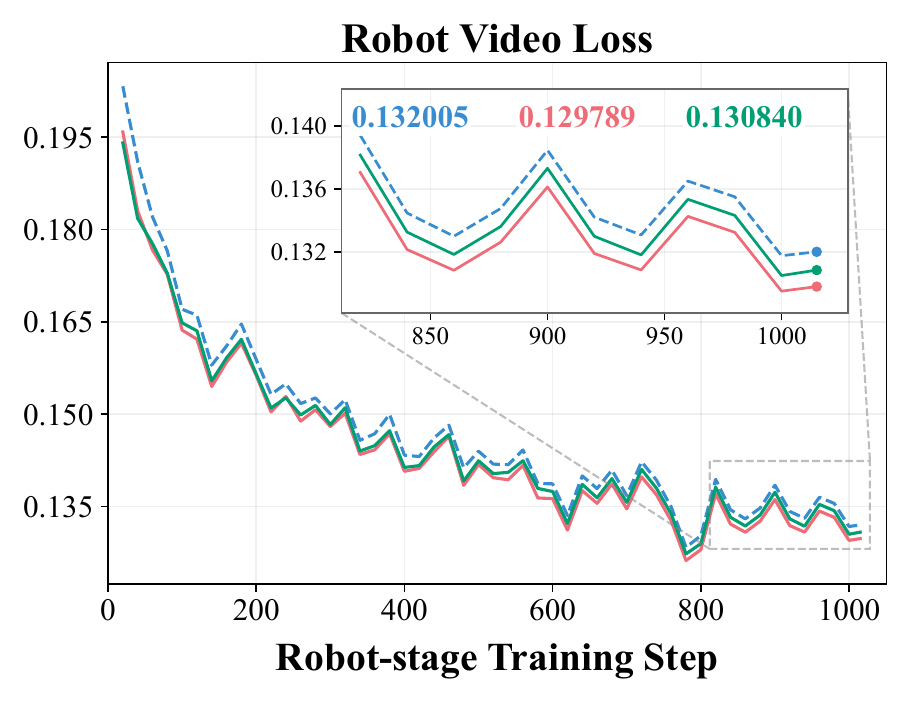}%
    \hspace{0.006\linewidth}%
    \includegraphics[width=0.497\linewidth]{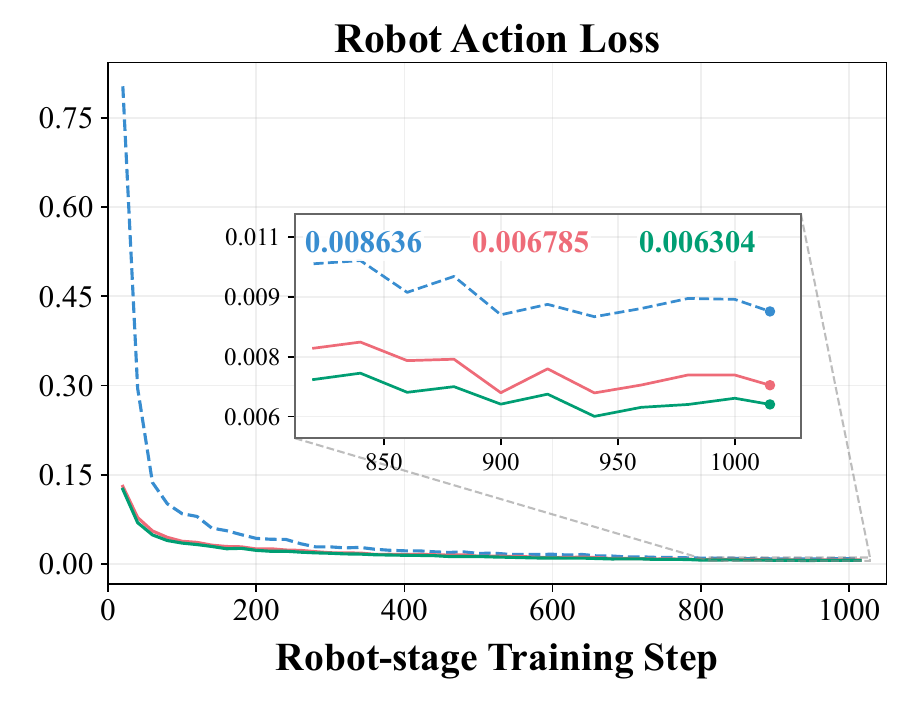}
    \par\vspace{-1mm}
    \includegraphics[width=0.55\linewidth]{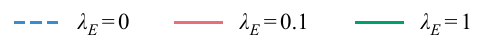}
    \par\vspace{-1.5mm}
    \caption{Robot-stage training losses for Ego-action weights $\lambda_E\in\{0,0.1,1\}$. Left: video loss; right: action loss. The Robot action weight is 1 in every run. Curves show raw logged points; insets show the last 20\% of training, with final values color-matched to the shared legend. Action-normalization statistics differ between the original zero-weight and 0.1 recipes.}
    \label{fig:ego_action_supervision}
\end{figure}

\paragraph{Robot losses reveal a trade-off between action and video prediction.}
Figure~\ref{fig:ego_action_supervision} shows how Ego-action supervision affects subsequent Robot-stage training, where every run uses action weight 1. For $\lambda_E=0,0.1,1$, final action losses are 0.008636, 0.006785, and 0.006304, while final video losses are 0.132005, 0.129789, and 0.130840. The 0.1 recipe has lower final losses in both modalities than the zero-weight recipe. Increasing the weight from 0.1 to 1 further lowers action training loss but raises video loss. This trade-off also appears in downstream success: weight 0.1 performs better in Clean, whereas weight 1 performs slightly better in Randomized (Table~\ref{tab:ego_action_weights}). Lower action training loss therefore does not identify a weight that is best across both settings.

\begin{figure}[!htbp]
    \centering
    \includegraphics[width=\linewidth]{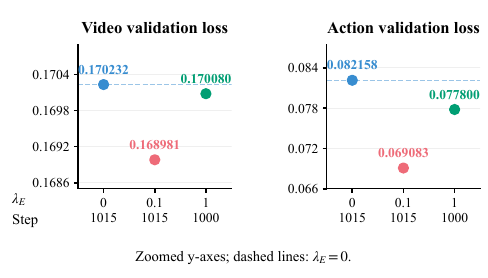}
    \caption{Robot validation losses on 100 episodes per recipe for $\lambda_E\in\{0,0.1,1\}$ under each recipe's normalization. The first two evaluations use step 1,015; the weight-1 evaluation uses step 1,000. These are individual evaluated checkpoints, not minima over training.}
    \label{fig:ego_action_validation}
\end{figure}

\paragraph{Held-out losses favor moderate Ego-action supervision.}
On 100 held-out Robot episodes, the 0.1 recipe has the lowest measured loss in both modalities among the three evaluated settings (Figure~\ref{fig:ego_action_validation}). Its action loss is 0.069083, compared with 0.082158 at weight 0 and 0.077800 at weight 1; the corresponding video losses are 0.168981, 0.170232, and 0.170080. Thus, the lowest action training loss at weight 1 does not translate into the lowest held-out action loss. These are recipe comparisons: the zero-weight and 0.1 recipes use different action-normalization statistics, and the weight-1 evaluation uses step 1,000 rather than step 1,015. Each setting has one evaluated checkpoint, so the reported values describe those checkpoints rather than minimum validation loss over training.

\begin{figure}[!htbp]
    \centering
    \includegraphics[width=\linewidth]{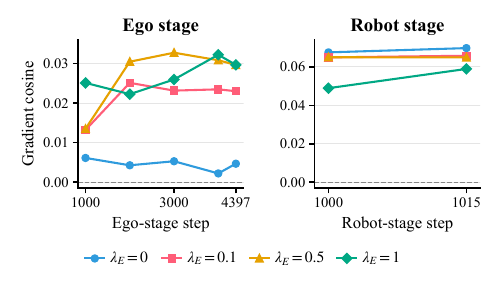}
    \caption{Video--action gradient cosine on a fixed set of 801 shared Video DiT parameter tensors. Left: Ego stage; right: Robot stage. Each point averages 100 episodes with two noise draws per episode; straight lines connect evaluated checkpoints without smoothing. The legend denotes Ego-action weight; Robot action weight is 1 in all runs. The zero-weight Ego action gradient is diagnostic.}
    \label{fig:ego_action_gradient_steps}
\end{figure}

\paragraph{Shared-gradient alignment does not determine downstream success.}
Figure~\ref{fig:ego_action_gradient_steps} compares the video- and action-loss gradients on the same 801 shared Video DiT parameter tensors across saved checkpoints. In the Ego stage, all three supervised recipes have higher mean cosine than the zero-weight recipe at every measured checkpoint. Weights 0.5 and 1 reach similar final Ego cosines (approximately 0.030), despite different downstream success rates (Table~\ref{tab:ego_action_weights}). This diagnostic therefore does not identify a uniquely favorable supervision weight. Appendix~\ref{app:action_supervision} reports the probe protocol and uncertainty estimates.

\paragraph{Camera coordinates improve Randomized success.}
We express Ego and Robot end-effector actions in camera coordinates so that both domains use the same coordinate convention. At $\lambda_E=0$, the Camera recipe improves Randomized success from 27.12\% to 28.04\% over Base, a gain of 0.92 percentage points; Clean success is slightly lower, at 86.20\% versus 86.72\%. This frame comparison supports the Camera convention for the Randomized setting. Enabling Ego-action supervision within that convention yields further gains in both settings at weights 0.1 and 1.

\begin{table}[H]
\centering
\footnotesize
\setlength{\tabcolsep}{4pt}
\caption{Action-coordinate comparison under $E\!\rightarrow\!R$ pretraining with $\lambda_E=0$. Each evaluation column uses 2,500 trials; parentheses give successes. Bold marks the highest observed success per column.}
\label{tab:action_coordinates}
\begin{tabular}{@{}lcc@{}}
\toprule
Frame & Clean (\%) $\uparrow$ & Randomized (\%) $\uparrow$ \\
\midrule
Base & \textbf{86.72} (2,168) & 27.12 (678) \\
Camera & 86.20 (2,155) & \textbf{28.04} (701) \\
\bottomrule
\end{tabular}
\end{table}

Each setting has one training run, and normalization and SFT configuration differences limit attribution to a single design choice. The joint-training rows change training order and serve as additional recipe comparisons. Appendix~\ref{app:action_supervision} provides the protocols, configuration audit, and supplementary gradient diagnostics.
\FloatBarrier

\subsection{How can egocentric and robot data be effectively integrated into pretraining?}
\label{sec:human_robot_integration}

\paragraph{Pretraining order.}
\label{sec:pretraining_order}

We compare sequential pretraining ($E\!\rightarrow\!R$) with joint pretraining ($E\!+\!R$), using nominal budgets of 100 hours of Ego data and 50 hours of Robot data. The sequential recipe completes an Ego pass before a Robot pass, whereas the joint recipe mixes both domains in a single pass. Neither recipe uses Ego-action supervision. Both pretrained models subsequently undergo the same RoboTwin SFT schedule: 7,518 steps on 16 GPUs with a global batch size of 1,024.

Figure~\ref{fig:order_pretraining} (Appendix~\ref{app:order_training}) shows pretraining losses and separate tail views for each stage. Joint losses aggregate mixed-domain batches, whereas sequential losses are measured within each domain. Downstream SFT loss diagnostics are provided in the same appendix.

\begin{table}[H]
\centering
\small
\setlength{\tabcolsep}{4pt}
\caption{Pretraining recipes and downstream success. Each column uses 2,500 trials (50 tasks $\times$ 50 trials). Parentheses report successful trials.}
\label{tab:pretraining_order}
\begin{tabular}{lcc}
\toprule
Pretraining recipe & Clean (\%) $\uparrow$ & Randomized (\%) $\uparrow$ \\
\midrule
$E\!\rightarrow\!R$ & 86.08 (2,152) & 20.92 (523) \\
$E\!+\!R$ & \textbf{86.64} (2,166) & \textbf{22.28} (557) \\
\bottomrule
\end{tabular}
\end{table}

Table~\ref{tab:pretraining_order} shows that joint pretraining improves Clean success by 0.56 percentage points and Randomized success by 1.36 points over the sequential recipe. This is a comparison of the available recipes: sequential pretraining uses 16 GPUs and a global batch of 1,024 (9,197 Ego and 5,016 Robot steps), while joint pretraining uses 32 GPUs and a global batch of 2,048 (7,106 mixed steps). The action-loader and normalization configurations also differ. Consequently, these single-run results do not isolate training order or establish statistical significance.

\paragraph{Egocentric--robot data ratio.}
\label{sec:pilot_ratio}

We fix the nominal Robot budget at $R\in\{10,30,50\}$ hours and vary the Ego budget over $E/R\in\{1,2,4,8\}$. All displayed runs train for one Ego epoch with video supervision, followed by one Robot epoch with video and base-frame end-effector action supervision. Appendix~\ref{sec:ratio_training_details} reports the completed validation evaluations in Fig.~\ref{fig:ratio_validation}, alongside training curves, settings, and checkpoint coverage.

Across overlapping Ego-stage steps, validation trajectories are close across the four ratios. Increasing the Ego budget extends the Ego training trajectory, so endpoint comparisons change both data volume and optimization exposure. Robot video and action losses need not favor the same allocation; the following matched-budget comparisons report both metrics.

The fixed-$R$ grid changes total data as it changes $E/R$, and therefore measures the marginal value of additional Ego pretraining at a fixed Robot budget, rather than an optimal allocation at fixed total data. Two existing subsets do hold nominal total duration fixed: $100/50$ versus $120/30$ (150 hours), and $60/30$ versus $80/10$ (90 hours). In both subsets, the higher-Robot-share run has lower measured Robot video and action validation losses. At Robot step 500, action loss is $0.1465$ versus $0.1748$ for the 150-hour pair, and $0.1764$ versus $0.2434$ for the 90-hour pair. Appendix~\ref{sec:budget_comparisons} plots these and three near-budget comparisons. These finite, single-run contrasts support a Robot-allocation benefit in the tested settings, not a universally optimal ratio; equal hours do not hold total computation fixed.

Later Robot checkpoints can also have higher validation loss despite falling training loss. We retain those increases rather than selecting only favorable endpoints. The 400/50 Robot stage is now complete: video validation loss reaches $0.1822$ at step 500 and $0.1855$ at the final step 5,016; action loss reaches $0.1364$ at step 1,000 and $0.1750$ at the final step. These observations retain the late-validation degradation. The 26 November snapshot includes both 200/50 and 240/30 Robot evaluations. Incomplete coverage and the absence of repeated-seed policy evaluations preclude identifying a universally optimal ratio.

\begin{figure}[H]
\centering
\includegraphics[width=\linewidth]{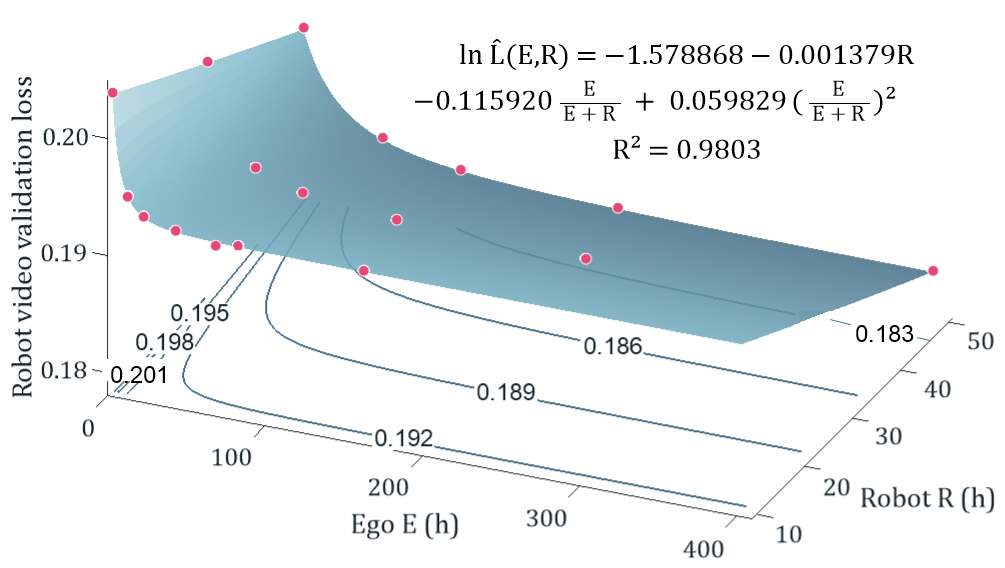}
\caption{\textbf{Three-dimensional Robot-video loss surface.} Height and color encode predicted loss over 0--400 Ego hours and 10--50 Robot hours. Darker colors indicate lower loss, and floor contours connect equal predictions. Coral circles show fitted loss at the 16 observed budget configurations. The reported $R^2$ is evaluated in sample on the original loss scale.}
\label{fig:ratio_surface_3d}
\end{figure}

\textbf{Joint response surface and cost-aware allocation.}
To summarize scale and composition jointly, we fit the minimum Robot video validation losses from all 16 completed configurations, including the three Robot-only baselines and the additional $160/10$ run. Figure~\ref{fig:ratio_surface_3d} shows the fitted response.
Across the 16 fitted configurations, predicted and measured losses have Pearson correlation $r=0.990123$. Figure~\ref{fig:ratio_loss_contours} shows fitted iso-loss contours and normalized descent directions, with a detail view of the early Ego regime and an overview extending to 500 Ego hours. These directions describe the unconstrained negative gradient in data hours; they do not impose an acquisition-cost constraint. Separately, if one Robot hour costs five Ego hours to acquire, equal-cost lines satisfy $E+5R=B$. Interior tangencies obey $\partial_R\ln\widehat L=5\partial_E\ln\widehat L$, with boundary allocations also requiring comparison.

For a fixed $R>0$, write $C=0.059828734$ and $p_*=0.115919874/(2C)$. Completing the square gives
\begin{equation}
\frac{\widehat L(E,R)}{\widehat L_{\min}(R)}-1
=\exp\!\left[C(p-p_*)^2\right]-1.
\label{eq:ratio_relative_tolerance}
\end{equation}
The model's exact minimum occurs at $E/R\approx31.01$. More practically, the smallest ratio whose predicted loss is within $0.1\%$ above this minimum is
\begin{equation}
\begin{split}
p_{\varepsilon}&=p_*-\sqrt{\ln(1+\varepsilon)/C},\\
\left(\frac{E}{R}\right)_{\min,\varepsilon}
&=\frac{p_{\varepsilon}}{1-p_{\varepsilon}}
\approx5.2310,\qquad \varepsilon=0.001.
\end{split}
\label{eq:ratio_point_one_percent}
\end{equation}
Thus, roughly five Ego hours per Robot hour approach the fitted fixed-$R$ minimum; the precise threshold is $5.23{:}1$ ($5{:}1$ gives a $0.1098\%$ gap). This data ratio is distinct from the assumed fivefold acquisition-cost ratio. It is independent of $R$ because the fitted log-loss separates Robot scale from composition, not because scale independence has been established empirically. The $31{:}1$ optimum extrapolates beyond the tested ratios. The $0.1\%$ criterion is an algebraic tolerance around the fitted minimum, not a confidence interval or a demonstrated experimental precision. These conclusions assume comparable data quality, distributions, and training settings across budgets.

\textbf{Fixed-Robot-budget ratio thresholds.}
The fixed-budget thresholds follow from the Robot-video model in Fig.~\ref{fig:ratio_surface_3d}. At fixed $R$, changing $E/R$ changes the relative gap to the fitted minimum; the minimum itself decreases with Robot scale as $\widehat L_{\min}(R)=\exp[-1.635017199-0.001378949577R]$. The normalized composition curve is independent of $R$ by construction of this separable model, rather than an independently verified scaling law.

\begin{figure}[H]
\centering
\includegraphics[width=\linewidth]{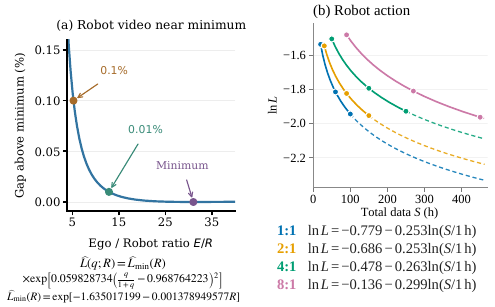}
\caption{\textbf{Robot video ratio sensitivity and Robot action scaling.} (a) Predicted Robot video loss relative to its fitted fixed-$R$ minimum, with the $0.1\%$ and $0.01\%$ thresholds and the extrapolated minimum marked. The fixed-$R$ model is printed below the panel. (b) Fixed-composition Robot action fits to the lowest measured complete 100-episode validation losses at 10, 30, and 50 Robot hours. Colors denote $E:R$. Circles show fitted values at the measured budgets, and dashed extensions project beyond each series' measured range.}
\label{fig:ratio_scaling_minima}
\end{figure}

Figure~\ref{fig:ratio_scaling_minima}a shows the near-minimum region. The full fixed-$R$ response and thresholds appear in Fig.~\ref{fig:ratio_symbolic_tolerance} in Appendix~\ref{sec:ratio_response_surfaces}. Without Ego data ($E/R=0$), the model predicts $\widehat L=1.057756\widehat L_{\min}(R)$; the first ratios reaching gaps of $5\%$, $0.1\%$, and $0.01\%$ are approximately $0.0703$, $5.2310$, and $12.8662$, respectively.

\textbf{Composition-dependent scaling rate.}
Regrouping the same experiments into fixed-composition series, we fit $\ln L=a+b\ln(S/1\,\mathrm{h})$, where $S=E+R$, to the lowest measured complete 100-episode validation loss at each budget (Fig.~\ref{fig:ratio_scaling_minima}b and Appendix~\ref{sec:ratio_response_surfaces}). For Robot action, the exponents are $b=-0.2530,-0.2531,-0.2626,-0.2990$ at $E:R=1:1,2:1,4:1,8:1$, respectively. Higher ratios therefore exhibit steeper fitted relative reductions in minimum action loss over the tested budgets, with 1:1 and 2:1 nearly tied. The 8:1 fit corresponds to an $18.72\%$ reduction per data doubling, versus $16.09\%$ at 1:1. Here $b=d\ln L/d\ln S$ measures relative scaling response, rather than raw loss reduction per hour or training speed. Neither video metric exhibits a monotonic ordering of $|b|$. Each fit has only three scale points, spans a different absolute budget range, and selects minima over unequal checkpoint counts. Using the last evaluated action losses instead makes 2:1 the steepest series. Thus, the minimum-action-loss trend does not establish a general advantage of higher ratios across metrics or checkpoint choices.

\paragraph{Data scaling.}
\label{sec:pilot_scale}

\begin{figure}[H]
\centering
\includegraphics[width=\linewidth]{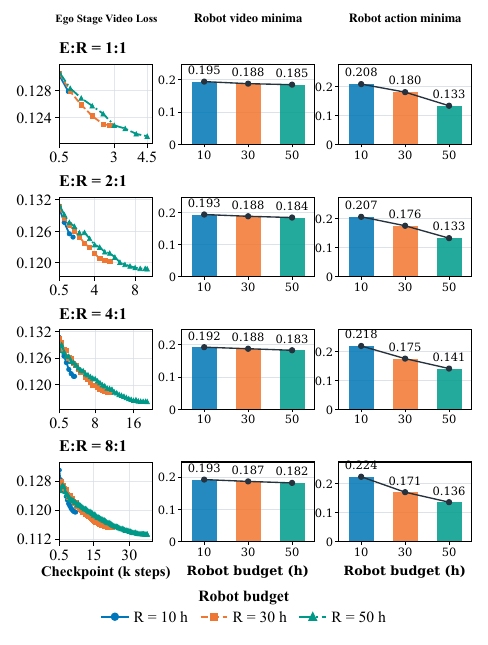}
\caption{\textbf{Validation at fixed composition and increasing scale.} Rows fix $E:R$. The left column shows Ego video validation trajectories. In the two Robot columns, each bar gives the lowest observed 100-episode validation loss for that metric and budget across evaluated checkpoints. Lines connect the three budget minima within each panel.}
\label{fig:scale_validation}
\end{figure}

We next hold $E:R$ fixed and increase both budgets, using Robot budgets 10, 30, and 50 hours. This is a regrouping of the ratio experiments, not an independent set of replications. Figure~\ref{fig:scale_validation} compares validation across budgets at each fixed ratio. Appendix~\ref{sec:scale_training_details} reports the corresponding training curves and observed stage lengths.

For the $1:1$ series, Robot video loss at step 500 decreases from $0.1968$ to $0.1898$ and $0.1852$ as the Robot budget increases from 10 to 30 and 50. Action loss at that checkpoint is $0.2343$, $0.1811$, and $0.1437$, respectively. The $2:1$ series likewise gives action losses of $0.2404$, $0.1764$, and $0.1465$. These nonzero-Ego runs share batch 1,024, but their preceding Ego-stage exposure differs with data scale; the comparisons do not hold total pretraining computation fixed.

Validation loss need not decrease throughout a run. For example, the $50/50$ run reaches Robot action loss $0.1334$ at step 1,500, followed by $0.1693$ at step 4,500. Robot-stage evaluations are now available at all three budgets for the $1:1$, $2:1$, $4:1$, and $8:1$ series. Within the completed 1:1 and 2:1 series, larger data budgets improve the measured validation losses at multiple shared Robot checkpoints. The refreshed figures include the 200/50 and 240/30 Robot sweeps. These observations do not establish a scaling law, guaranteed monotonic endpoint improvement, or downstream policy-success gains.

\paragraph{Model scaling.}
\label{sec:model_scale}

We examine whether the benefit of Ego-to-Robot pretraining transfers across model configurations, complementing the data-scale study in Section~\ref{sec:pilot_scale} and the Model Scale axis in Figure~\ref{fig:scale2act_teaser}. We compare Wan2.1-VACE-1.3B and Wan2.2-TI2V-5B. For each backbone, we report an SFT-only baseline and a model additionally pretrained with 100 hours of Ego data followed by 50 hours of Robot data before downstream SFT. Here, SFT-only denotes omission of this additional Ego--Robot pretraining, rather than training the entire backbone from random initialization.

\begin{table}[H]
\centering
\small
\setlength{\tabcolsep}{3pt}
\caption{\textbf{Model scale and C2C success.} Clean-setting success rates (\%) over 2,500 trials per setting. $E\!\rightarrow\!R$ uses 100 hours of Ego data followed by 50 hours of Robot data before SFT. Gain is measured in percentage points relative to the corresponding SFT-only baseline.}
\label{tab:model_scale}
\begin{tabular}{lrrr}
\toprule
Backbone & SFT-only & $E\!\rightarrow\!R$ + SFT & Gain \\
\midrule
Wan2.1-VACE-1.3B & 85.60 & \textbf{87.16} & +1.56 \\
Wan2.2-TI2V-5B & 85.40 & \textbf{86.08} & +0.68 \\
\bottomrule
\end{tabular}
\end{table}

Additional pretraining improves C2C success for both backbones (Table~\ref{tab:model_scale}), by 1.56 percentage points for the 1.3B configuration and 0.68 points for the 5B configuration. The larger configuration does not obtain higher success in these runs: the pretrained 1.3B model reaches 87.16\%, compared with 86.08\% for the pretrained 5B model. Thus, these results support evaluating pretraining benefits within each backbone rather than assuming that a larger model will perform better. Because the two configurations also differ in backbone family and variant, this comparison does not isolate parameter count or establish a model-scaling law.

\paragraph{Instruction granularity.}
\label{sec:instruction_supervision}

Instruction comparisons between original, fixed-duration, and event-level labels require separately matched experiments.

\subsection{Implications for pipeline design}

The coverage studies motivate selection using complementary visual and action features. The action study (Section~\ref{sec:ego_action}) supports retaining valid Ego-action labels and using a common camera-coordinate convention for Ego and Robot end-effector targets, with the frame comparison showing higher Randomized success. These findings guide target preparation and validity masks in the training adapter; the supervision weight remains a separate recipe choice evaluated through downstream success. Section~\ref{sec:pipeline} specifies Scale2Act-Forge, including coverage selection, validity checks, and native-time training-data preparation. Segmentation and instruction labeling remain optional pending their own controlled comparisons.

\section{Scale2Act-Forge: A Unified Data Curation Pipeline}
\label{sec:pipeline}
\label{sec:data_experiments}

Scale2Act-Forge constructs Scale2Act-Atlas from heterogeneous human and robot episodes through source-specific quality control, budgeted diversity selection, and event-level segmentation and annotation (Figure~\ref{fig:quality_control}). Quality control establishes the eligible pool, selection controls unique source hours, and annotation supplies local supervision. An adapter turns the curated references into temporally aligned training windows. Following the selection study in Section~\ref{sec:pilot_diversity}, we use motion--scene--instruction coverage (MSI) with absolute duration costs as the default selector; each training recipe declares its annotation stages and label source.

\subsection{Source-specific quality control}
\label{sec:qc}

Each episode retains its source identity, task text, video/action pointers, native timing, and available calibration. Video checks assess readability, visual quality, and temporal consistency; robot checks assess action schemas, trajectory validity, and calibrated geometry where available. Egocentric checks additionally assess camera motion and hand-track coverage and continuity. Required failures exclude episodes before selection. Missing calibration leaves geometry checks unavailable, and reconstructed human trajectories retain their provenance. Thresholds are configured per source rather than treated as shared physical bounds across embodiments. Modality and dimension masks identify which human signals each training recipe can use. Reports record acceptance, failure reasons, warnings, and check status (Appendix~\ref{sec:forge_qc_details}).

\subsection{MSI diversity selection}
\label{sec:data_selection}

Selection operates independently within each source's duration budget. MSI uses first-frame visual features, semantic and lexical instruction features, and pose-aligned motion descriptors; exported actions retain their original schema. Let $\mathcal U\ne\varnothing$ be the fixed QC-qualified source pool and $\mathcal S\subseteq\mathcal U$ the selected episodes. For $u,i\in\mathcal U$, $k_m(u,i)\in[0,1]$ denotes similarity in modality $m\in\{V,T,D\}$ (visual, text, dynamics). Define
\begin{equation}
 C_m(\mathcal S;\mathcal U)=\frac{1}{|\mathcal U|}
 \sum_{u\in\mathcal U}\max_{i\in\mathcal S}k_m(u,i),
 \label{eq:shared_coverage}
\end{equation}
with $C_m(\varnothing;\mathcal U)=0$. Omitting fixed $\mathcal U$, MSI averages the three coverages:
\begin{equation}
 F_{\mathrm{MSI}}(\mathcal S)=\tfrac13\big[C_V(\mathcal S)+C_T(\mathcal S)+C_D(\mathcal S)\big].
 \label{eq:msi_objective}
\end{equation}
Algorithm~\ref{alg:coverage_selection} selects the feasible episode with the largest marginal coverage gain per actual second. Durations $d_i>0$ and budget $B\ge0$ are in seconds. The reference pool stays fixed; only the feasible set $\mathcal A$ shrinks as the remaining budget $r$ decreases. Ties use ascending stable episode IDs. Complete episodes consume actual durations, without equal task quotas. Cached coverage, lazy updates, source allocations, and comparison recipes (M, MS, MSI$^{\dagger}$) are detailed in Appendix~\ref{sec:forge_selection_details}.

\begin{algorithm}[t]
\caption{Source-wide budgeted MSI selection}
\label{alg:coverage_selection}
\begin{algorithmic}[1]
\STATE \textbf{Input:} pool $\mathcal U$, similarities $k_m$, durations $d_i$, budget $B$
\STATE $\mathcal S\gets\varnothing$; $r\gets B$
\WHILE{an unselected episode fits $r$}
    \STATE $\mathcal A\gets\{i\in\mathcal U\setminus\mathcal S:d_i\le r\}$
    \STATE $i^\star\in\displaystyle\arg\max_{i\in\mathcal A}\frac{F_{\mathrm{MSI}}(\mathcal S\cup\{i\})-F_{\mathrm{MSI}}(\mathcal S)}{d_i}$
    \STATE $\mathcal S\gets\mathcal S\cup\{i^\star\}$; $r\gets r-d_{i^\star}$
\ENDWHILE
\STATE \textbf{return} selected complete episodes $\mathcal S$
\end{algorithmic}
\end{algorithm}

\subsection{Event segmentation and instruction refinement}
\label{sec:segmentation}

A vision--language model receives the episode instruction and timestamped multi-camera contact sheets, and predicts intervals $(t_s,t_e,\ell)$ with provisional instructions. Boundaries follow completed manipulation events and visible state changes, such as acquiring an object or opening a container. Approach and alignment belong to the surrounding event. Transport is grouped with the placement or transfer it achieves unless it produces an independent state change. Intervals cover the episode, allowing overlapping concurrent manipulations; long-video chunks are restored to the episode clock and checked for temporal coverage.

\begin{figure*}[t]
    \centering
    \includegraphics[width=\textwidth]{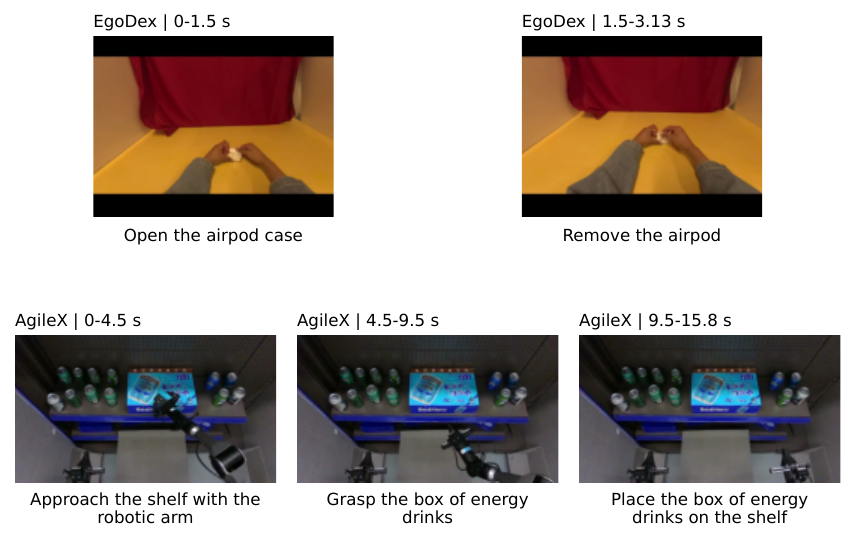}
    \caption{Subtask annotations for a human EgoDex episode and a robot AgileX episode. Each interval pairs its saved instruction and episode-relative timestamps with a frame sampled at the interval midpoint, accounting for the episode's offset in the source video.}
    \label{fig:segment_examples}
\end{figure*}

Optional refinement processes each fixed interval in a separate request, using the previous, current, and next intervals' visual context to correct its label's action, object, or destination. Accurate labels retain their meaning; vague or incorrect descriptions are revised using visible evidence. Neighboring intervals resolve object identity and manipulation stage, while the output describes only the current event. Outputs use concise English imperatives while preserving interval count, order, and boundaries. The 350-hour Ego/250-hour Robot adapter configuration uses segmentation labels; refined labels can be selected explicitly. Appendix~\ref{sec:temporal_annotation} gives annotation settings and fallback handling; Figure~\ref{fig:segment_examples} shows saved segmentation outputs.

\subsection{Native-time adaptation and reproducibility}
\label{sec:native_adapter}

The adapter binds the chosen local instruction to training windows contained within its segment. Native timestamps align observations and actions; validity masks exclude padded or missing targets. Available human action labels are retained, and human and robot end-effector targets share a camera-coordinate convention. Annotation-frame sampling controls the annotation model's visual context and does not resample the native training data. Versioned manifests preserve source identities, selected episodes, annotation provenance, native ranges, parent-episode offsets, and training configurations. Each build also records normalization statistics for its selected robot population. Reports distinguish original episode hours from summed segment duration, since overlapping annotations may expose the same source time more than once. Together with coverage visualizations, these artifacts support inspection and reproduction of each curated dataset.

\section{Scale2Act-\texorpdfstring{$\Sigma$}{Sigma}}
\label{sec:experiments}

Scale2Act-$\Sigma$ instantiates the recipe from Scale2Act-Study on data curated by Scale2Act-Forge. We evaluate its downstream policy performance and pretraining data efficiency.

\subsection{Experimental setup}

Following OpenWAM~\cite{wang2026openwam}, we couple a pretrained Wan2.2-TI2V-5B video DiT with a 1.02B-parameter ActionDiT through joint self-attention at all 30 layers. Action tokens attend to both streams; video tokens attend only to video. The shared 80-dimensional action interface encodes camera-coordinate end-effector positions, 6D rotations, and gripper apertures for both arms; masks restrict supervision to 20 populated coordinates and valid hands and time steps.

Pretraining uses 803,037 episodes (6,446.38 hours) from six Ego and Robot sources, with window-count sampling yielding 50.82\% Ego and 49.18\% Robot samples. All datasets use their original annotations. Each full window spans 33 source frames, providing nine visual observations and 32 action targets. Following Section~\ref{sec:ego_action}, we jointly optimize $\mathcal{L}_{\mathrm{video}}$ and $\mathcal{L}_{\mathrm{action}}$ with flow matching, using $\lambda_E=0.1$ and Robot action weight 1. We configure 234,928 updates (one window epoch) at global batch 2,880 on 120 A800 80GB GPUs. Appendix~\ref{sec:sigma_pretraining_details} gives the data composition, full objective, and optimization details.

Comparisons share the architecture, action interface, downstream adaptation, and RoboTwin/RoboDojo evaluation protocol. Baselines use random or motion-balanced selection from a common source pool. We report task success, seed uncertainty, and training cost under declared data and training budgets. \TODO{Finalize adaptation, evaluation, and budget protocols.}

\subsection{Main results: policy performance and data efficiency}

At matched data budgets, we assess whether Forge selection improves policy success. We also compare $N$ curated hours with a larger $M$-hour baseline ($N<M$) to quantify unique-data savings. \TODO{Add performance, uncertainty, and cost for matched-budget and $N$-versus-$M$ comparisons.}

\subsection{Ablations of diversity-driven selection}

At fixed source and duration budgets, we ablate motion, scene, and instruction coverage and compare absolute with task-relative duration costs, following Section~\ref{sec:pilot_diversity}. \TODO{Add controlled selection and quality-filter ablations with composition and exposure statistics.}

\subsection{Efficiency across data budgets}

Curated and baseline scaling curves use matched source allocations, varying Ego hours with Robot data fixed and scaling both domains proportionally. We report unique data hours separately from optimization steps and GPU hours; computational savings must include curation costs. \TODO{Add policy-success curves against data hours and compute.}

\subsection{Additional analysis and limitations}

Coverage and failure analyses characterize the selected distribution. Feature-based coverage can miss task-relevant variation, annotations retain source errors, and simulation results support claims only for the evaluated tasks and embodiments. \TODO{Add task distributions and representative failures.}

\ScaleActRealPage

\section{Real-World Adaptation}
\label{sec:real_world}

We extend the study to real-world bimanual manipulation by adapting the model pretrained on the Diversity-v2 Absolute-Time selection recipe. This initialization follows sequential Ego-to-Robot pretraining; we use the final robot-stage checkpoint at step 12,892. Real-data supervised finetuning is a subsequent adaptation stage, distinct from the selection of the pretraining population.

\paragraph{Tasks and demonstrations.}
We use the AgileX dual-arm subset of the real LeRobot-v3 data, with head and wrist camera recordings. The illustrated real-world tasks are folding a towel in a specified order of directions and placing vegetables into matching slots in an instructed sequence. We use 1,500 training episodes and 194 episode-disjoint validation episodes, with normalization statistics computed from the training split. Figure~\ref{fig:real_world_tasks} illustrates these two tasks using selected frames from the training demonstrations.

\paragraph{Post-training setup.}
We initialize both the video and action model from the pretrained checkpoint and finetune with video and action supervision. The loader converts the recorded bimanual end-effector poses and gripper signals into the model's action representation. The current recipe uses 10 training epochs on eight GPUs, a per-GPU batch size of 32, four gradient-accumulation steps (effective batch size 1,024), and a learning rate of $10^{-4}$. Episode membership and preprocessing are fixed by explicit manifests to keep training and validation data separate.

\paragraph{Evaluation.}
Held-out video and action losses measure offline adaptation. Real-world policy evaluation will additionally report task completion over repeated physical trials, including whether the instructed ordering is respected. This separates imitation of recorded trajectories from successful closed-loop execution. \TODO{Add verified physical-trial protocols, baseline comparisons, and results when available.}

\section{Conclusion}
\label{sec:conclusion}

Scale2Act pairs controlled design studies with a data-curation pipeline. Scale2Act-Study examines which data-selection and supervision choices matter under a fixed budget; Scale2Act-Forge implements the resulting design through source-specific validity checks, joint visual--action coverage selection, and native-time training-data preparation.

On \red{[benchmarks]}, Scale2Act-Forge \red{[verified policy result]} using \red{[N]} hours, compared with \red{[baseline result]} using \red{[M]} hours. Matched-budget comparisons and component ablations \red{[verified finding about selection]}. \TODO{Replace each placeholder with results from the frozen evaluation protocol; distinguish unique-data reduction from training-compute savings.} Together, these results characterize when diversity-driven curation improves the use of human and robot experience for manipulation.

\FloatBarrier
\section*{AI Disclosure Statement}
OpenAI ChatGPT and Codex were used to assist with drafting and revising manuscript text, implementation and debugging, result tabulation, visualization scripts, and LaTeX formatting. OpenAI image-generation tools were also used to explore decorative wordmark designs for the teaser. These generated designs are illustrative and are not experimental observations or evaluation results. Reported numerical results are drawn from experiment records and supplied evaluation summaries, rather than generated by these tools. The authors remain responsible for the accuracy, originality, reproducibility, and interpretation of all submitted content.

\bibliographystyle{icml2027}
\bibliography{main}

% ICML permits appendices after the references in the same PDF.
% \input{sec/X_suppl}

\clearpage
\appendix
\section{Implementation Details and Data Diagnostics}
\label{sec:methods_details}

Internal run labels map the paper terminology to existing artifacts: M corresponds to M-B, MS to V3, and MSI$^{\dagger}$/MSI to V2-rel\_t/V2-abs\_t. Forge uses MSI with absolute duration costs; the other recipes are comparisons in Section~\ref{sec:pilot_diversity}.

\subsection{Diversity selection: validation losses and policy success}
\label{sec:diversity_validation}

\begin{table}[!ht]
    \centering
    \caption{\textbf{Diversity selection: validation losses and downstream policy success.} Losses use 1,000 Ego and 1,000 Robot episodes; both Robot metrics use the same episodes. C2C/C2R success rates (\%) each use 2,500 trials. Bold marks the best value per column. $\dagger$ denotes task-normalized duration costs; unmarked MSI uses absolute duration. MS uses Ego step 15,923 and intermediate Robot step 12,000 for validation.}
    \label{tab:pilot_diversity_validation}
    \footnotesize
    \setlength{\tabcolsep}{2pt}
    \renewcommand{\arraystretch}{1.1}
    \begin{tabular}{@{}lrrr rr@{}}
        \toprule
        & \multicolumn{3}{c}{Validation loss $\downarrow$} & \multicolumn{2}{c}{Success (\%) $\uparrow$} \\
        \cmidrule(lr){2-4}\cmidrule(l){5-6}
        Selection recipe & \shortstack{Ego\\video} & \shortstack{Robot\\video} & \shortstack{Robot\\action} & C2C & C2R \\
        \midrule
        M & 0.153640 & 0.139120 & \textbf{0.020634} & 85.36 & 31.08 \\
        \addlinespace[2pt]
        MS & \textbf{0.113892} & \textbf{0.132297} & 0.047233 & 85.24 & 33.24 \\
        \addlinespace[2pt]
        MSI$^{\dagger}$ & 0.151923 & 0.136443 & 0.028885 & 86.16 & 34.00 \\
        \addlinespace[2pt]
        MSI & 0.153063 & 0.137347 & 0.027881 & \textbf{86.56} & \textbf{34.04} \\
        \bottomrule
    \end{tabular}
\end{table}

Table~\ref{tab:pilot_diversity_validation} reports validation losses alongside downstream policy success. The validation losses give a different ranking. MS has the lowest reported Ego and Robot video losses, whereas M has the lowest Robot action loss. Both MSI variants improve Robot video loss over M but have higher action loss. Thus, the best pretraining loss on one modality does not consistently identify the best adapted policy. These are complete-recipe comparisons: feature construction, coverage aggregation, and task scheduling also differ. The validation checkpoint mismatch, including the intermediate MS Robot checkpoint, further prevents interpreting the loss table as an exposure-matched comparison of fully converged models.

\begin{figure*}[t]
\centering
\includegraphics[width=\textwidth]{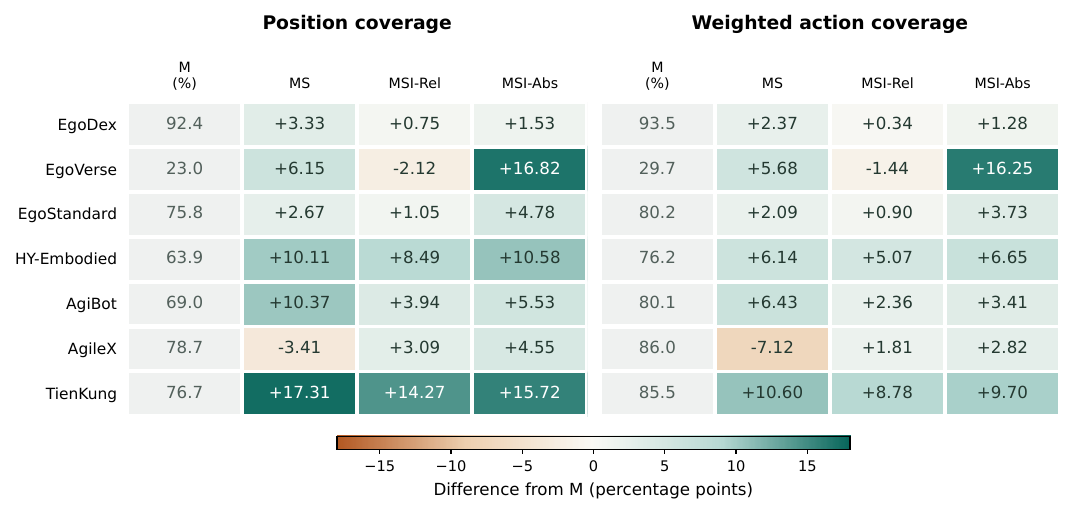}
\caption{Four-recipe coverage audit across seven sources. Gray M cells give M coverage in percent; colored cells give each alternative's difference from M in percentage points. Left: position-feature coverage. Right: the weighted four-block action coverage. All methods use the same valid reference pool within each source and the production task-local source-camera feature space. Positive and negative changes are both shown. Selected hours differ in some snapshots (Table~\ref{tab:coverage_snapshot_hours}); these are descriptive data diagnostics, not matched-budget policy results.}
\label{fig:coverage_diagnostics}
\end{figure*}

\subsection{Candidate identity, quality control, and source allocation}
\label{sec:forge_qc_details}

Each episode record retains a stable source ID, task text, video and action pointers, native timestamps or rates, action schemas, and available calibration. Video checks cover decodability, exposure, blur, repeated or frozen frames, timestamp consistency, and required-view synchronization. Robot action checks assess schema completeness, finite values, temporal discontinuities, static or frozen trajectories, and configured joint or gripper constraints. Where robot descriptions and calibration are available, forward kinematics and projection checks assess geometric consistency.

Egocentric checks additionally assess camera motion, locomotion, hand-detection coverage, and hand-track continuity. Native and reconstructed trajectories retain distinct provenance. Available hand geometry, camera poses, and projection consistency are checked according to the source configuration. Missing calibration leaves the corresponding check unavailable. Episode reports retain acceptance, failure reasons, warnings, metrics, and check status; required failures exclude a record before selection. Thresholds and enabled checks are source-specific rather than shared physical bounds across embodiments. Modality and dimension masks identify unavailable or reconstructed signals for the training adapter.

The inspected 350-hour human / 250-hour robot selection configuration allocates the source budgets in Table~\ref{tab:source_budgets}. Budgets constrain complete episodes, so realized hours may fall slightly below the target. Selected counts can differ under the same cap; configuration identity links a population to its training run.

\begin{table}[h]
\centering\small
\caption{Source duration caps in the inspected 600-hour selection recipe.}
\label{tab:source_budgets}
\begin{tabular}{@{}llr@{}}
\toprule
Domain & Source & Budget (h)\\\midrule
Human & EgoDex & 70.00\\
Human & EgoVerse & 85.00\\
Human & EgoStandard & 100.00\\
Human & HY-Embodied & 95.00\\\midrule
Robot & AgiBot World Beta & 78.95\\
Robot & AgileX & 131.58\\
Robot & TienKung & 39.47\\\bottomrule
\end{tabular}
\end{table}

\subsection{MSI selection and temporal costs}
\label{sec:forge_selection_details}

The MSI selector is implemented in the \texttt{v2core} package under \texttt{Old\_Pipeline}. It operates independently on each qualified source pool, with every eligible episode serving as a reference throughout selection. Reference episodes have equal weight; duration enters ranking and feasibility. Visual, task-text, and motion coverage have equal weights, as in Equation~\ref{eq:msi_objective}. Algorithm~\ref{alg:coverage_selection} describes the source-wide selection rule; it does not rank separately within tasks or merge task queues.

\paragraph{Visual and instruction features.}
The visual representation uses the episode's actual first frame and CLIP's pre-projection, LayerNorm-normalized classification (CLS) token. The text branch normalizes Unicode and whitespace and combines multilingual sentence features with character 2--5-gram term frequency--inverse document frequency (TF--IDF). The hybrid text similarity weights semantic and lexical components by $0.75$ and $0.25$. TF--IDF is fit on unique instruction strings. Opaque task IDs distinguish exact labels but do not provide interpretable natural-language semantics. Let $z_i^m$ be the unit-$\ell_2$ descriptor of episode $i$ in modality $m$. Similarities are clipped cosines,
\begin{equation}
 k_m(u,i)=\max\!\left(0,\min\!\left(1,\langle z_u^m,z_i^m\rangle\right)\right).
\end{equation}

\paragraph{Motion features.}
For each arm, positions and rotations are aligned to the first valid end-effector pose:
\begin{equation}
 \widetilde p_t=R_0^\top(p_t-p_0),\qquad
 \widetilde R_t=R_0^\top R_t.
\end{equation}
Spatial occupancy uses a shared grid within the coordinate group; descriptors also summarize orientation occupancy, translation and rotation speed, low-speed time, and net motion direction. Gripper features are included only where source metadata mark them reliable. These transformations construct selection features; they do not rewrite exported training actions.

\paragraph{Ranking costs and feasibility.}
For a candidate $i$, the score is
\begin{equation}
 g(i\mid\mathcal S)=\frac{F_{\mathrm{MSI}}(\mathcal S\cup\{i\})-F_{\mathrm{MSI}}(\mathcal S)}{c_i}.
 \label{eq:coverage_gain}
\end{equation}
The default MSI uses $c_i=d_i$, the actual episode duration in seconds. Let $q(i)$ denote the task group of episode $i$, identified by its normalized exact instruction string. The comparison MSI$^{\dagger}$ instead uses
\begin{equation}
 c_i=\operatorname{clip}\!\left(\frac{d_i}{\operatorname{median}_{j\in\mathcal U:\,q(j)=q(i)}d_j},\,0.5,\,2\right).
 \label{eq:relative_cost}
\end{equation}
The medians are fixed from the complete candidate pool before selection and remain unchanged as the feasible set shrinks. A one-record task consequently has relative cost one. In both variants the cost exponent is one; only ranking uses $c_i$, while feasibility and budget accounting always use actual seconds $d_i$. Neither variant imposes equal task quotas.

\paragraph{Cached coverage and lazy updates.}
For each modality and reference episode, the implementation maintains the best similarity to the selected set. A candidate's marginal gain is the mean positive increase over these cached values. A priority queue stores gain-per-cost scores, iteration stamps, and stable episode IDs; ties follow ascending IDs. Stale scores are recomputed against the current selected set and reinserted; an episode is accepted only when its current score is maximal among feasible candidates. Batched reevaluation retains all remaining candidates in the queue. After acceptance, the cached coverage and actual remaining duration are updated. Selection ends when no remaining whole episode fits, including when remaining gains are zero. The reference pool remains fixed: there is no anchor subsampling or unrelated remainder-filling order.

\subsection{MS and M comparison recipes}
\label{sec:forge_comparison_details}

\paragraph{MS features.}
MS uses cached L2-normalized first-frame embeddings and decoded source actions, grouped by task within each dataset. The corresponding code is \texttt{diversity.py} and the \texttt{v3core} selection module. Four motion blocks describe position, translational differences per unit time, an orientation proxy, and temporal differences of that proxy. For each task and block, min--max ranges fit on pooled valid samples map coordinates into an $8\!\times\!8\!\times\!8$ grid. The resulting 512-bin histogram receives a square-root transform and L2 normalization before clipped cosine comparison.

The orientation proxy consists of the first three entries of each flattened source rotation matrix. Translation and proxy-rotation differences use all valid adjacent samples with positive timestamp differences. Proxy differences are not calibrated geodesic angular velocities. If valid poses have no valid adjacent pair, the implementation retains pose coverage and uses a neutral zero-speed sample. Arm selection is configurable. MS retains source action coordinates rather than aligning every trajectory to its initial pose.

For each fixed task pool, let $\mathcal S$ denote its selected subset. Applying Equation~\ref{eq:shared_coverage} with MS feature kernels gives visual coverage $C_V^{\mathrm{MS}}$ and motion-block coverages $C_b^{\mathrm{MS}}$. Suppressing the task pool, MS defines
\begin{equation}
 \begin{aligned}
 C_D^{\mathrm{MS}}(\mathcal S)&=\sum_{b=1}^4 w_b C_b^{\mathrm{MS}}(\mathcal S),\\
 F_{\mathrm{MS}}(\mathcal S)&=C_V^{\mathrm{MS}}(\mathcal S)C_D^{\mathrm{MS}}(\mathcal S),
 \end{aligned}
\end{equation}
with motion-block weights $(0.5,0.2,0.2,0.1)$ and actual-duration ranking costs. Per-task greedy orders use deterministic ties and can be reused across budgets. The source merge starts tasks in ascending order of their first candidate's duration, then repeatedly takes the next fitting episode from the task with the least selected duration. It preserves task-local order and admits complete episodes only. Task IDs organize ranking and merging without entering a text-similarity kernel. No submodular approximation guarantee is asserted for the product objective.

\paragraph{M scheduling.}
M is a class-balancing baseline: supplied nominal motion signatures form queues, and the scheduler prioritizes groups according to accumulated selected duration, with deterministic episode ordering. It does not compare visual or task-text embeddings. Existing source manifests can additionally use task/action/duration balancing, so ``dynamics only'' describes the absence of visual and task-text similarity rather than the absence of every task identifier. M, MS, MSI$^{\dagger}$, and MSI are complete-recipe comparisons: descriptors, objectives, and scheduling differ, so they do not form a single-factor ablation.

\subsection{Feature-coverage diagnostics}
\label{sec:forge_coverage_audit}

Figure~\ref{fig:coverage_diagnostics} compares all four recipes using the task-local audit. Position coverage is the mean nearest-selected clipped cosine in the position block; action coverage combines position, translation speed, orientation proxy, and proxy-rotation speed with weights $0.5/0.2/0.2/0.1$. Reference aggregation is episode-weighted within each source. Selected samples are included; these are not held-out performance scores. The audit feature space is distinct from MSI's pose-aligned selection descriptors.

Coverage changes depend on the source. For example, MS increases EgoDex position coverage by 3.33 percentage points but decreases AgileX by 3.41 points. Position is only one component of the action representation and does not summarize velocity or orientation coverage. Figure~\ref{fig:scene_position_coverage} in the Study reports the complementary scene, action, and instruction diagnostics.

The audit uses a common valid source-camera feature pool for all four fixed selections and reports missing, unmatched, or invalid-feature records separately. Stored validation checks reference identity, count and duration conservation, task aggregation, and blocked versus direct cosine computation. Table~\ref{tab:coverage_snapshot_hours} records the resulting valid selected hours. Budgets and candidate versions were not rematched for this audit. Many EgoVerse tasks contain one reference episode; their coverage is binary, so its aggregate should not be read as cross-task semantic generalization. These measurements also differ from the earlier legacy feature-space audit and must not be merged with its values.

% Generated by scripts/build_spatial_2d.py; valid-feature pool hours, not requested budgets.
\begin{table}[!ht]
\centering\small\setlength{\tabcolsep}{3.5pt}
\caption{Selected hours in the common valid-feature pool used for Fig.~\ref{fig:coverage_diagnostics}. These snapshots are not a matched-budget rerun.}
\label{tab:coverage_snapshot_hours}
\begin{tabular}{@{}lrrrr@{}}
\toprule
Source & M & MS & MSI$^{\dagger}$ & MSI\\\midrule
EgoDex & 70.00 & 70.00 & 70.00 & 70.00 \\
EgoVerse & 83.78 & 84.69 & 85.00 & 85.00 \\
EgoStandard & 100.00 & 100.00 & 100.00 & 100.00 \\
HY-Embodied & 95.00 & 89.43 & 95.00 & 95.00 \\
AgiBot & 78.94 & 78.95 & 78.95 & 78.95 \\
AgileX & 131.58 & 131.51 & 131.58 & 131.58 \\
TienKung & 39.47 & 39.47 & 39.47 & 39.47 \\
\bottomrule
\end{tabular}
\end{table}

\subsection{Temporal annotation}
\label{sec:temporal_annotation}

\paragraph{Visual context and event definition.}
The 350/250 annotation configuration specifies Qwen3.6-27B with 0.5-second frame sampling. Segmentation contact sheets contain up to 20 timestamped, 224-pixel tiles per camera. The episode instruction supplies task context, and domain-specific prompts describe human, robot, or UMI demonstrations using shared event and label conventions. The runner consumes \texttt{start\_sec}, \texttt{end\_sec}, and \texttt{subtask} for each interval. A subtask is defined by a completed manipulation event and its visible state change, such as acquiring or releasing an object, opening or closing a container, or producing a tool effect. Approach, alignment, grasp adjustments, pauses, and retreat are included in the surrounding event. Transport belongs to the placement or transfer it achieves unless it produces an independently completed state change. Figure~\ref{fig:segment_examples} pairs saved segmentation labels with midpoint frames from the source recordings.

\paragraph{Long episodes and temporal validation.}
The runner divides long episodes into 120-second request chunks, adding a remainder shorter than two seconds to the preceding chunk. Predicted times are shifted back to episode time, and adjacent intervals with identical normalized labels are merged. Intervals that remain longer than 120 seconds receive a further segmentation request; request failure yields deterministic bounded pieces carrying the initial label. Schema and full-episode coverage checks trigger retries for malformed outputs. Boundary normalization clips times to the episode range, and additional checks record duration, overlap, and label-form findings as quality flags. Concurrent events retain their overlapping intervals. The prompt requests segments longer than two seconds and favors 2--10-second events; the duration diagnostic flags intervals shorter than two seconds. These settings, flags, and annotation outputs accompany the data recipe.

\paragraph{Fixed-boundary refinement.}
The runner samples five frames per available camera from each of the previous, current, and next intervals, assembling 336-pixel tiles. Each request includes the episode instruction, current provisional label, neighboring candidate labels, and explicitly grouped visual context. The provisional label serves as a prior for minimal correction: accurate action--object descriptions retain their meaning, vague labels gain specificity, and incorrect actions, objects, destinations, or state changes are revised using visible evidence. Neighboring intervals help resolve object identity and manipulation stage; the output describes the current interval. Human and robot labels share a concise English imperative form naming the action and manipulated object, with a destination or result when visually supported and central. The runner preserves interval count and order and asserts equality of input and output boundary pairs. Successful revisions receive model status; an enabled seed-label fallback preserves the initial instruction and records the request error.

\subsection{Native-time adaptation and reproducibility}
\label{sec:forge_adapter_details}

The adapter accepts Stage 3 segmentation labels or Stage 4 refined labels. The 350/250 adapter configuration selects Stage 3. Each exported segment records its instruction source, parent-episode offset, native half-open range, and raw data pointers; the loader uses the segment instruction as its text prompt. Training windows remain within the segment, and native timestamps align video observations with action targets. Validity masks exclude missing or padded targets; modality and dimension masks retain the provenance of unavailable or reconstructed signals, which are enabled only by the corresponding recipe. Human and robot end-effector targets use the shared camera-coordinate convention described in Section~\ref{sec:native_adapter}.

Annotation sampling determines the visual context sent to the annotation model and does not change native training-data rates. Each build publishes segment indexes, selection manifests, annotation identities, validity masks, and normalization statistics for the same robot population. Reports separately record original episode duration, summed segment duration, and interval-union duration, retaining the contribution of overlapping annotations. Pointer-range audits, source hashes, coverage visualizations, and versioned configurations identify the resulting training population and support its reproduction.

\subsection{Scale2Act-\texorpdfstring{$\Sigma$}{Sigma} pretraining details}
\label{sec:sigma_pretraining_details}

\paragraph{Data mixture and training objective.}
Table~\ref{tab:sigma_pretraining_data} lists the six sources, totaling 3,364.35 hours of Ego data and 3,082.02 hours of Robot data. Sampling follows the training-window population without additional source reweighting. We jointly optimize video and action flow matching with independently sampled noise levels. Following Section~\ref{sec:ego_action}, let $\mathcal{L}_{\mathrm{video}}(i)$ and $\mathcal{L}_{\mathrm{action}}(i)$ denote the per-sample losses, including timestep weighting and valid-target reduction. For a minibatch of $B$ samples, with $s_i\in\{E,R\}$ indicating the Ego or Robot domain, the objective is
\begingroup
\setlength{\abovedisplayskip}{6pt}
\setlength{\belowdisplayskip}{6pt}
\setlength{\abovedisplayshortskip}{3pt}
\setlength{\belowdisplayshortskip}{3pt}
\begin{equation}
\begin{aligned}
\mathcal{L}=\frac{1}{B}\sum_{i=1}^{B}
\left[\mathcal{L}_{\mathrm{video}}(i)+\lambda_{s_i}\mathcal{L}_{\mathrm{action}}(i)\right],\\
\lambda_E=0.1,\qquad\lambda_R=1.
\end{aligned}
\label{eq:sigma_pretraining_loss}
\end{equation}
\endgroup
The action loss averages over valid time-coordinate cells within each sample before applying $\lambda_{s_i}$ and averaging over the minibatch. These loss weights are separate from the source sampling proportions.

\paragraph{Temporal sampling and conditioning.}
We preserve each source's timing. Visual observations use source-frame offsets $0,4,\ldots,32$, and action targets use offsets $1,\ldots,32$; window starts advance by one source frame. Each nonempty episode shorter than 33 frames contributes one padded sample, with repeated terminal video frames and masked padded targets. This yields 676,591,675 training windows. The multiview input canvas has resolution $384\times320$. Color jitter is applied before the frozen VAE, which encodes the augmented frames online. Task text is supplied through cached UMT5 embeddings. The first conditioning video latent attends only to itself; subsequent video latent blocks attend to all video blocks. Proprioceptive conditioning is masked in this run.

\paragraph{Action supervision and implementation.}
Position targets use shared training-population 1st/99th-percentile normalization; rotation and gripper coordinates use their prescribed ranges. The video stream is initialized from Wan2.2 pretrained weights; the video VAE and UMT5 text encoder remain frozen. The per-GPU batch size is 24 with gradient accumulation set to one. AdamW uses a peak learning rate of $10^{-4}$, 5\% linear warmup, cosine decay to $10^{-6}$, $\beta=(0.9,0.95)$, weight decay 0.01, and gradient-norm clipping at 1.0. Training uses bfloat16 and DeepSpeed ZeRO-2 with gradient checkpointing disabled, together with the integrated OpenWAM/RBA computation and input optimizations. The random seed is 42. Table~\ref{tab:sigma_pretraining_optimization} lists the optimization settings.

% Source and optimization tables remain in the appendix.
\begin{table*}[t]
\centering
\small
\caption{Scale2Act-$\Sigma$ pretraining data. Sample shares follow the training-window population and differ from duration shares. Window counts include one padded sample per nonempty short episode.}
\label{tab:sigma_pretraining_data}
\begin{tabular}{@{}lrrrr@{}}
\toprule
Source & Episodes & Hours & Windows (M) & Sample share (\%) \\
\midrule
EgoDex & 110,346 & 155.20 & 13.231 & 1.96 \\
EgoStandard & 226,260 & 2,797.05 & 294.841 & 43.58 \\
EgoVerseSlices & 276,065 & 412.10 & 35.742 & 5.28 \\
AgiBotWorld-Beta & 50,722 & 736.27 & 77.894 & 11.51 \\
SCJD AgileX & 113,674 & 2,071.02 & 220.021 & 32.52 \\
SCJD TienKung & 25,970 & 274.74 & 34.863 & 5.15 \\
\midrule
Total & 803,037 & 6,446.38 & 676.592 & 100.00 \\
\bottomrule
\end{tabular}
\end{table*}

\begin{table}[t]
\centering
\small
\caption{Configured optimization for Scale2Act-$\Sigma$. The one-epoch budget is a
planned horizon; final training and evaluation results are reported separately.}
\label{tab:sigma_pretraining_optimization}
\begin{tabular}{@{}ll@{}}
\toprule
Parameter & Value \\
\midrule
GPUs / distributed mode & 120 A800 80GB / ZeRO-2 \\
Per-GPU / global batch & 24 / 2,880 \\
Gradient accumulation & 1 \\
Configured updates & 234,928 (one window epoch) \\
Optimizer / betas & AdamW / $(0.9,0.95)$ \\
Peak / minimum learning rate & $10^{-4}$ / $10^{-6}$ \\
Warmup / decay & 5\% (11,746 steps) / cosine \\
Weight decay / grad clip & 0.01 / 1.0 \\
Precision / grad checkpointing & bfloat16 / disabled \\
Action weights, $\lambda_E$ / $\lambda_R$ & 0.1 / 1 \\
Seed / save interval & 42 / 1,000 updates \\
\bottomrule
\end{tabular}
\end{table}

\FloatBarrier
\section{Ratio Experiments: Training Curves and Protocol}
\label{sec:ratio_training_details}

\paragraph{Design and supervision.}
The ratio grid fixes each nominal Robot budget $R\in\{10,30,50\}$ and varies the Ego-to-Robot budget ratio over $1,2,4,8$. The displayed recipe performs sequential pretraining: one complete Ego epoch with action/proprioception supervision masked and action-loss weight zero, followed by one Robot epoch initialized from the completed Ego stage. The inspected campaign uses the \texttt{pku\_base\_eef\_abs} reader and native base-frame end-effector targets. These settings belong to this campaign and should not be conflated with the separate camera-frame action-supervision comparison. Robot-index and normalization-statistics provenance are fixed for each budget. The Robot stage loads Ego model weights through the finetune path and initializes a fresh optimizer and learning-rate schedule; full optimizer/scheduler states are restored only for interruption recovery within the same stage. This campaign does not compare optimizer-state retention against resetting.

\begin{figure}[!htbp]
\centering
\includegraphics[width=\linewidth]{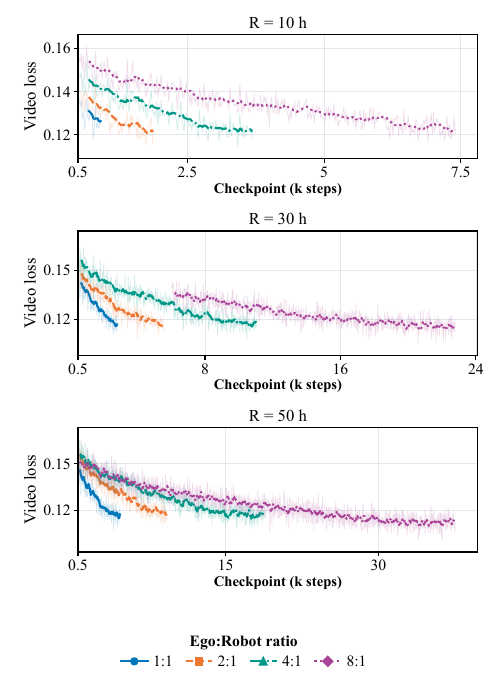}
\caption{\textbf{Ratio study: Ego video training loss.} Each panel fixes $R$, with colors denoting $E:R$. Faint raw losses and trailing 11-record means retain their observed stage-local extent. All four displayed ratios have Ego and Robot training records at each budget.}
\label{fig:ratio_train_ego}
\end{figure}

\paragraph{Training configuration and horizontal axes.}
The standard launcher uses 16 GPUs, 64 samples per GPU, and gradient accumulation one, for a global batch of 1,024. The completed $400/50$ Ego and Robot stages instead use 64 GPUs and 16 samples per GPU, retaining batch 1,024. The learning rate is $10^{-4}$. Training windows contain 33 native timesteps, video stride four, and window stride one; tail-window padding is disabled. Logged steps are local to a stage. With accumulation one, these also count optimizer updates in this campaign; they are never concatenated across Ego and Robot stages. \begin{figure}[!htbp]
\centering
\includegraphics[width=\linewidth]{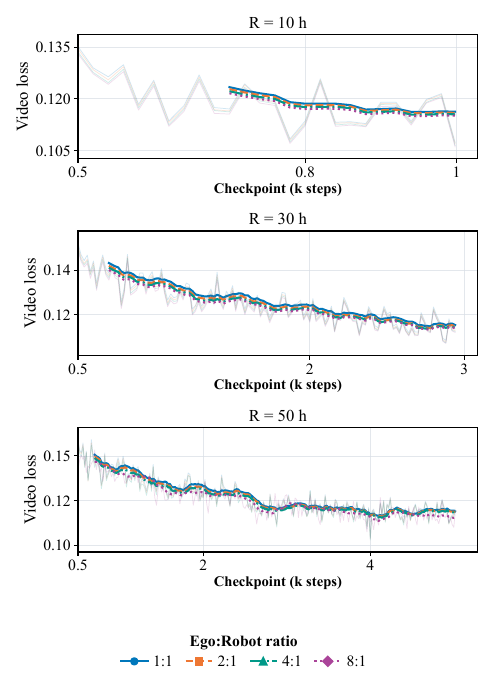}
\caption{\textbf{Ratio study: Robot video training loss.} The increase in some held-out video curves in Fig.~\ref{fig:ratio_validation} is not visible from training loss alone. All four ratios are shown at each Robot budget.}
\label{fig:ratio_train_robot_video}
\end{figure}

\begin{figure}[!htbp]
\centering
\includegraphics[width=\linewidth]{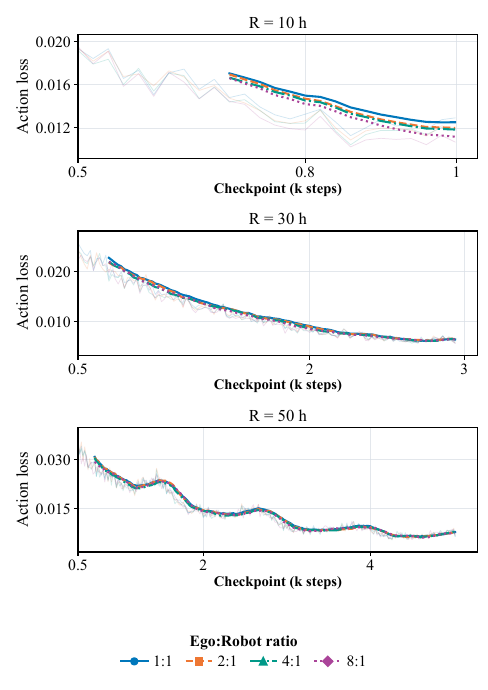}
\caption{\textbf{Ratio study: Robot action training loss.} The action target is base-frame end-effector motion. Low training loss does not imply a corresponding improvement in held-out action loss or closed-loop policy success. Plotting and missing-data rules match Fig.~\ref{fig:ratio_train_ego}.}
\label{fig:ratio_train_robot_action}
\end{figure}

\begin{figure}[!tbp]
\centering
\includegraphics[width=\linewidth]{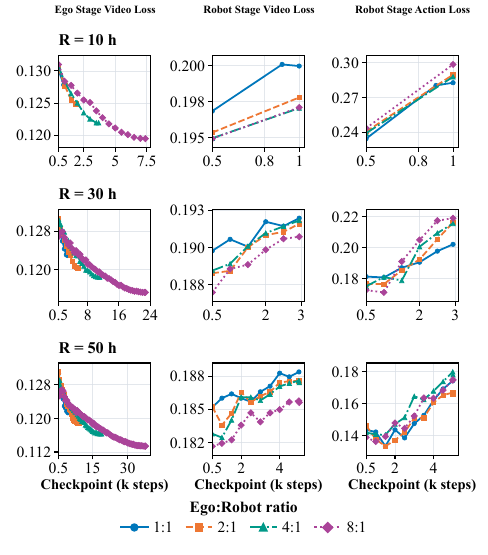}
\caption{\textbf{Validation under different Ego--Robot ratios.} Rows fix the Robot budget; colors denote $E/R$. Points are completed 100-episode evaluations. Axes show stage-local steps in thousands, with independent panel scales. The four ratios are 1:1, 2:1, 4:1, and 8:1 at each Robot budget.}
\label{fig:ratio_validation}
\end{figure}

\paragraph{Recorded losses and checkpoint coverage.}
Figures~\ref{fig:ratio_train_ego}, \ref{fig:ratio_train_robot_video}, and \ref{fig:ratio_train_robot_action} show the three supervised losses. Faint lines are raw logged values; darker lines are trailing arithmetic means of up to 11 records, computed separately across continuous log ranges. The validation curves in Fig.~\ref{fig:ratio_validation} are unsmoothed. The measurement snapshot was updated on 26 November 2026, including the 200/50 and 240/30 Robot sweeps and the extended 400/50 Ego sweep. It contains 355 completed 100-episode checkpoint evaluations across 12 settings. Curves stop at their observed endpoints. Missing stages are labeled rather than imputed, and a logged endpoint is not evidence that its checkpoint was successfully saved or evaluated. Table~\ref{tab:ratio_observed_progress} separates logged progress from completed 100-episode checkpoint evaluations.

\begin{table}[!ht]
\centering\small
\caption{Observed stage progress and completed 100-episode checkpoint evaluations at the 26 November 2026 snapshot. Progress is the last logged step / prescribed steps and does not certify a usable checkpoint. A dash denotes no recorded stage.}
\label{tab:ratio_observed_progress}
\setlength{\tabcolsep}{3pt}
\begin{tabular}{@{}r rr rr@{}}
\toprule
$E/R$ & Ego progress & Robot progress & \multicolumn{2}{c}{Valid ckpts}\\
\cmidrule(l){4-5}
 & & & Ego & Robot\\
\midrule
10/10 & 914/914 & 998/998 & 3 & 4\\
20/10 & 1,866/1,866 & 998/998 & 5 & 3\\
40/10 & 3,685/3,685 & 998/998 & 9 & 3\\
80/10 & 7,397/7,397 & 998/998 & 16 & 3\\
30/30 & 2,808/2,808 & 2,940/2,940 & 7 & 7\\
60/30 & 5,555/5,555 & 2,940/2,940 & 12 & 7\\
120/30 & 11,040/11,040 & 2,940/2,940 & 24 & 7\\
240/30 & 22,771/22,771 & 2,940/2,940 & 47 & 7\\
50/50 & 4,611/4,611 & 5,016/5,016 & 10 & 11\\
100/50 & 9,197/9,197 & 5,016/5,016 & 20 & 12\\
200/50 & 18,854/18,854 & 5,016/5,016 & 39 & 12\\
400/50 & 37,531/37,531 & 5,016/5,016 & 76 & 11\\
\bottomrule
\end{tabular}
\end{table}

\paragraph{Validation under different ratios.}
Figure~\ref{fig:ratio_validation} collects the completed 100-episode validation evaluations at each fixed Robot budget.

\paragraph{Interpretation.}
The Ego curves continue to decrease over a larger range when more Ego data are used, while some Robot training losses become small well before their validation losses improve. These are descriptive optimization traces from one recorded run per setting, not repeated-seed estimates. No confidence intervals are inferred from checkpoints within a run. Stage length, data budget, batch size, and checkpoint availability must be considered together before attributing differences to the Ego--Robot ratio. A diagnosis of overfitting additionally requires controlling the held-out population and stochastic evaluation conditions; these curves alone do not establish that diagnosis.

\FloatBarrier
\section{Scale Experiments: Training Curves and Coverage}
\label{sec:scale_training_details}

\paragraph{Fixed-composition comparisons.}
The scale analysis reorganizes the same experiment grid into fixed ratios $E:R\in\{1:1,2:1,4:1,8:1\}$. Within each row, the nominal Robot budget takes values 10, 30, and 50, and the Ego budget is increased proportionally. This view changes the comparison axis, not the underlying measured runs, so it must not be treated as additional independent evidence beyond the ratio analysis. The supervision, base-frame action targets, learning rate, window construction, and training batches are those specified in Appendix~\ref{sec:ratio_training_details}.

\begin{figure}[!htbp]
\centering
\includegraphics[width=\linewidth]{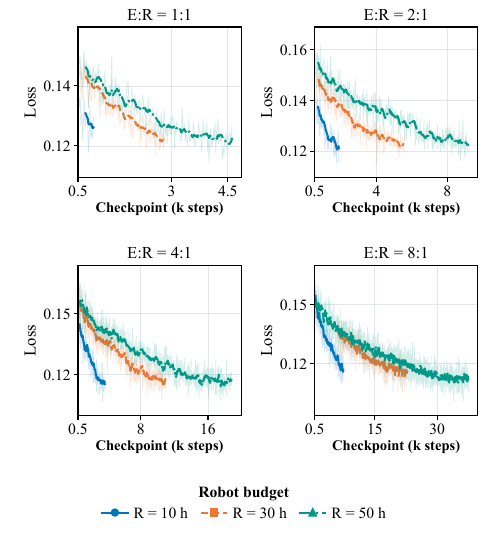}
\caption{\textbf{Scale study: Ego video training loss.} Each panel fixes $E:R$; colors denote Robot budgets 10, 30, and 50, with proportional Ego budgets. Raw losses and trailing means use the same frozen records as the ratio figures.}
\label{fig:scale_train_ego}
\end{figure}

\begin{figure}[!htbp]
\centering
\includegraphics[width=\linewidth]{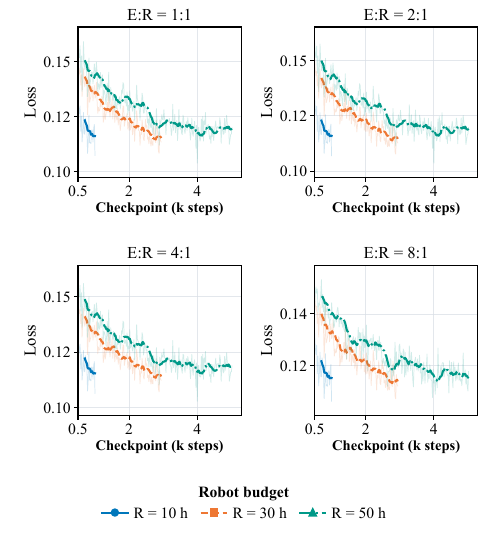}
\caption{\textbf{Scale study: Robot video training loss.} The standard series use 16 GPUs, while 400/50 uses 64 GPUs at the same global batch of 1,024. Longer curves reflect more training windows at larger budgets.}
\label{fig:scale_train_robot_video}
\end{figure}

\begin{figure}[!htbp]
\centering
\includegraphics[width=\linewidth]{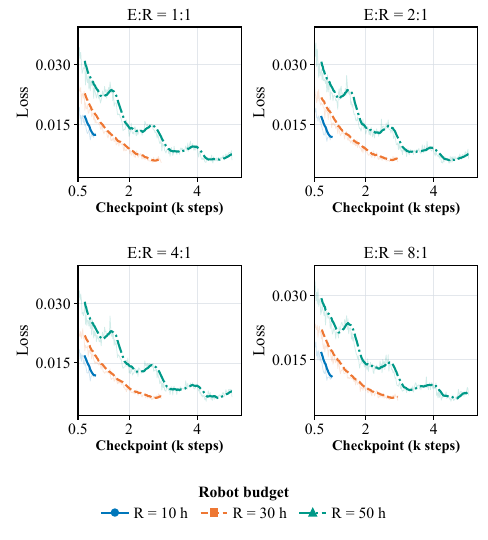}
\caption{\textbf{Scale study: Robot action training loss.} Panels separate data composition from scale. The visualization shows available optimization traces only; in particular, a single recorded $R=10$ curve in a higher-ratio panel is not a completed three-scale comparison.}
\label{fig:scale_train_robot_action}
\end{figure}

\paragraph{Exposure and coverage.}
Figures~\ref{fig:scale_train_ego}, \ref{fig:scale_train_robot_video}, and \ref{fig:scale_train_robot_action} retain stage-local logged steps. A prescribed epoch covers more windows when the dataset is larger, so both the amount of data and optimization exposure change. The plots neither align endpoints by stretching curves nor extrapolate unfinished stages. The $1:1$, $2:1$, $4:1$, and $8:1$ series contain Ego and Robot records at all three scales. Table~\ref{tab:ratio_observed_progress} gives the common coverage inventory and should be read together with these panels.

\paragraph{Relation to validation and policy evaluation.}
The larger-budget $1:1$ and $2:1$ runs have lower measured Robot validation losses at several shared checkpoints, even when their training-loss traces are close. This supports reporting held-out results alongside training curves. Because preceding Ego exposure and total training duration also increase, the present series is not a fixed-compute scaling study. Neither a power-law fit nor a preferred high-ratio recipe is established by the incomplete grid. Policy success, repeated training seeds, and controlled evaluation populations remain separate requirements for claims about downstream gains.

\clearpage
\onecolumn
\section{Equal- and Near-Budget Allocation Comparisons}
\label{sec:budget_comparisons}

The fixed-Robot grid does not by itself fix the total data budget. We therefore regroup existing runs into two exactly equal-duration pairs and three approximate-budget contrasts. The figures in this section show only complete 100-episode checkpoint evaluations, without smoothing, extrapolation, or inferred uncertainty. Axes are stage-local steps, and vertical scales are independent. Equal nominal hours are not a fixed-compute control: stage allocations and training exposure differ. These are the same recorded runs, not independent replications.

At 150 and 90 total hours, allocating more hours to Robot yields lower measured Robot video and action validation losses in the tested pairs. Ego curves are close at overlapping steps; a later Ego endpoint also entails more Ego updates. No single optimal ratio or downstream success ordering is established. The 200/50 versus 240/30 contrast now includes both Robot validation sweeps.

\begin{figure}[!tbp]
\centering
\includegraphics[width=\textwidth]{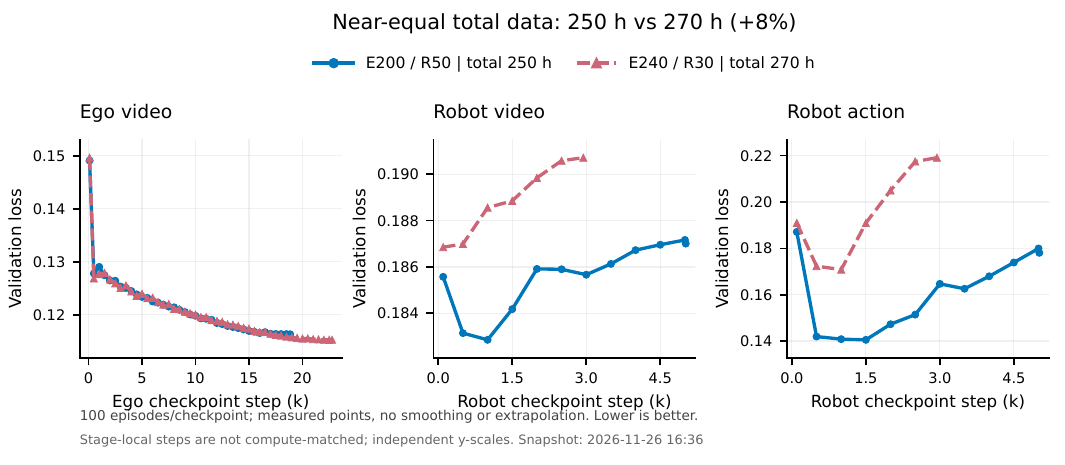}
\caption{200/50 versus 240/30: 250 versus 270 total hours (8\% difference). Both Ego and Robot validation sweeps are included in the 26 November snapshot. Points are measured validation losses; lower is better.}
\label{fig:budget_01_200_50_vs_240_30}
\end{figure}

\begin{figure}[!tbp]
\centering
\includegraphics[width=\textwidth]{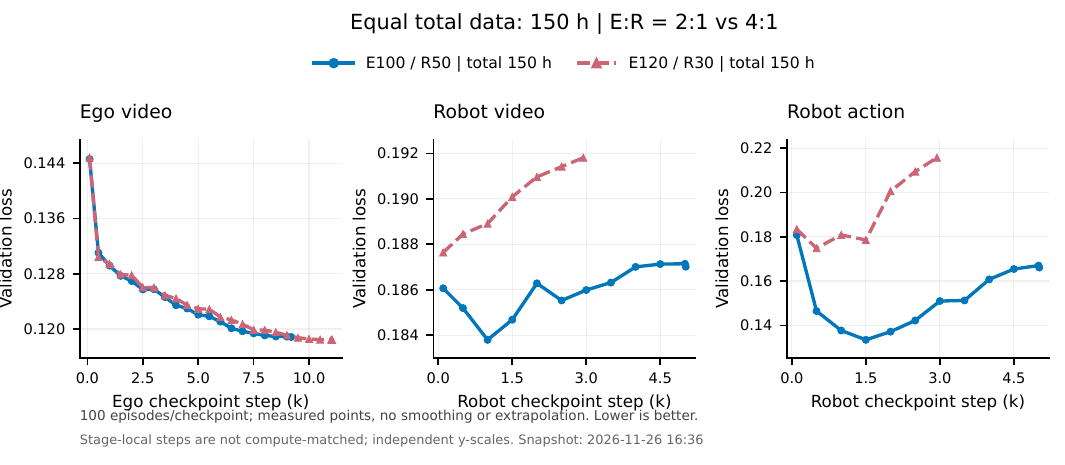}
\caption{100/50 versus 120/30: exactly 150 total hours, with ratios 2:1 and 4:1. Points are measured validation losses; lower is better.}
\label{fig:budget_02_100_50_vs_120_30}
\end{figure}

\begin{figure}[!tbp]
\centering
\includegraphics[width=\textwidth]{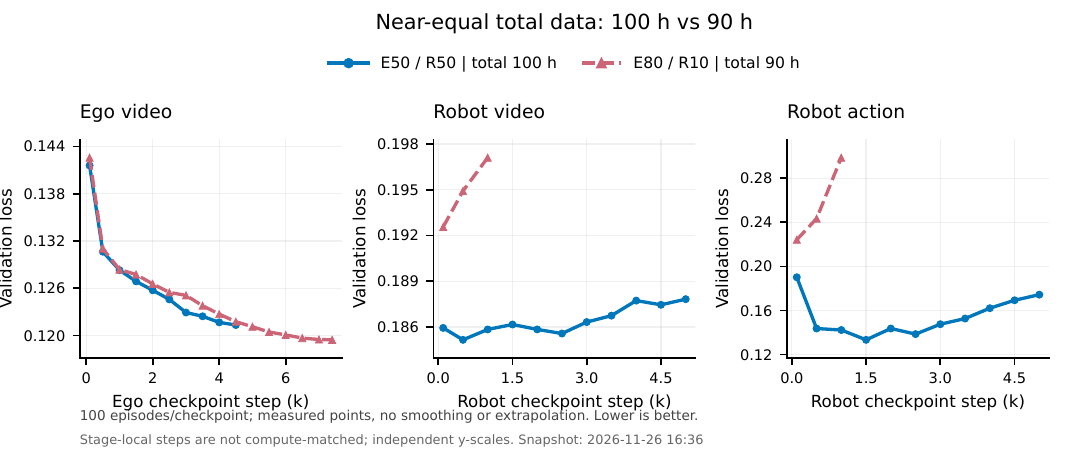}
\caption{50/50 versus 80/10: approximately matched total budgets of 100 and 90 hours, with ratios 1:1 and 8:1. Points are measured validation losses; lower is better.}
\label{fig:budget_03_50_50_vs_80_10}
\end{figure}

\begin{figure}[!tbp]
\centering
\includegraphics[width=\textwidth]{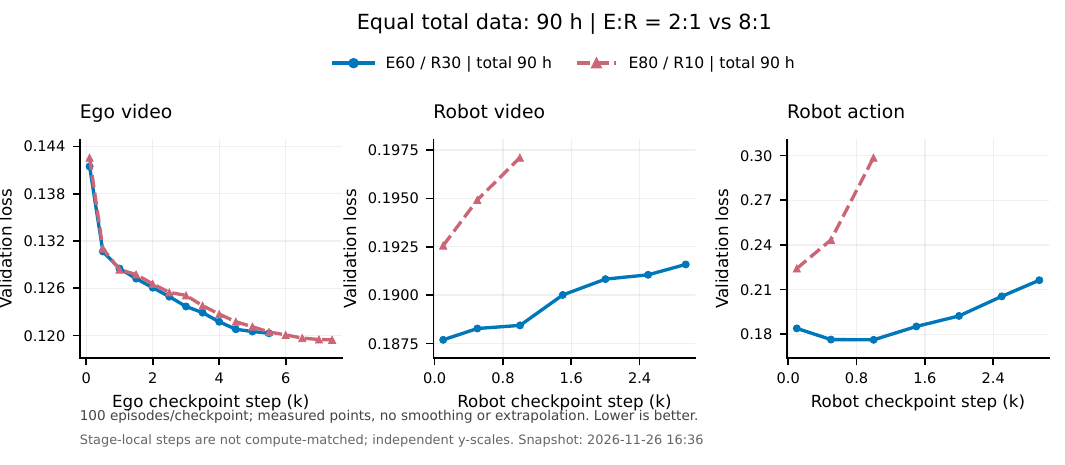}
\caption{60/30 versus 80/10: exactly 90 total hours, with ratios 2:1 and 8:1. Points are measured validation losses; lower is better.}
\label{fig:budget_04_60_30_vs_80_10}
\end{figure}

\begin{figure}[!tbp]
\centering
\includegraphics[width=\textwidth]{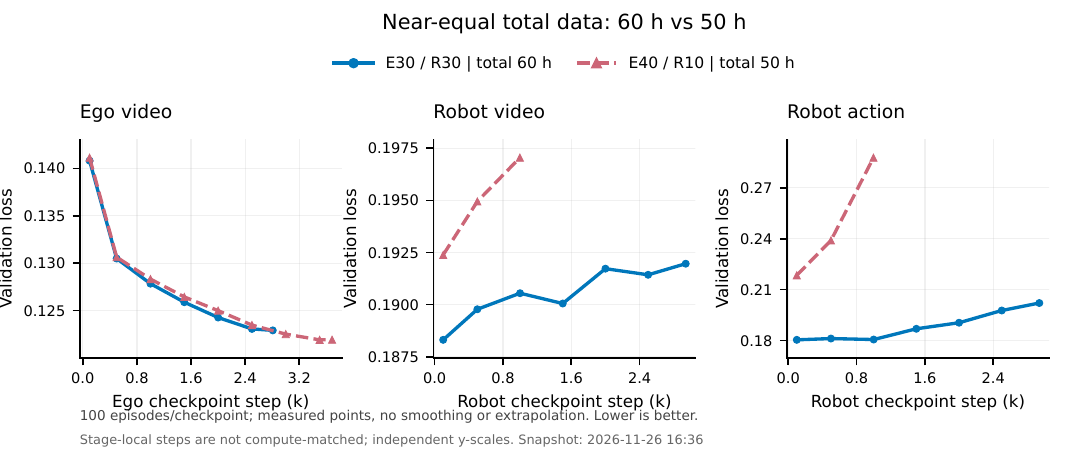}
\caption{30/30 versus 40/10: 60 versus 50 total hours, with ratios 1:1 and 4:1. Points are measured validation losses; lower is better.}
\label{fig:budget_05_30_30_vs_40_10_vs_0_50}
\end{figure}

\clearpage
\twocolumn

\FloatBarrier
\section{Empirical response surfaces for data scale and composition}
\label{sec:ratio_response_surfaces}
We aggregate the lowest observed 100-episode validation loss independently for each metric and experiment. The displayed grid comprises 12 settings: ratios 1:1, 2:1, 4:1, and 8:1 at Robot budgets 10, 30, and 50 hours, with 355 completed checkpoint evaluations. Ratio and Scale regroup the same experiments. All response surfaces are refitted using only these 12 settings and restricted to their observed design hull.
Writing $S=E+R$, $r=E/R$, and $p=r/(1+r)$, the fitted models are
\begin{align}
\widehat L_{EV}&=0.118647226(E/100)^{-0.031631646},\\
\log\widehat L_{RV}&=-1.599315154-0.012851087(R/10)\\
&\quad-0.066402572p+0.026852199p^2,\\
\log\widehat L_{RA}&=-1.456981196-0.113882989(R/10)\\
&\quad+0.056101485p.
\end{align}
Each model uses 12 settings. Leave-one-experiment-out RMSEs for Ego video, Robot video, and Robot action are 0.000281, 0.000708, and 0.006836, respectively. These empirical fits summarize observed minima; they do not establish a causal allocation optimum or downstream policy gains.
\begin{figure}[!htbp]\centering
\includegraphics[width=.49\linewidth]{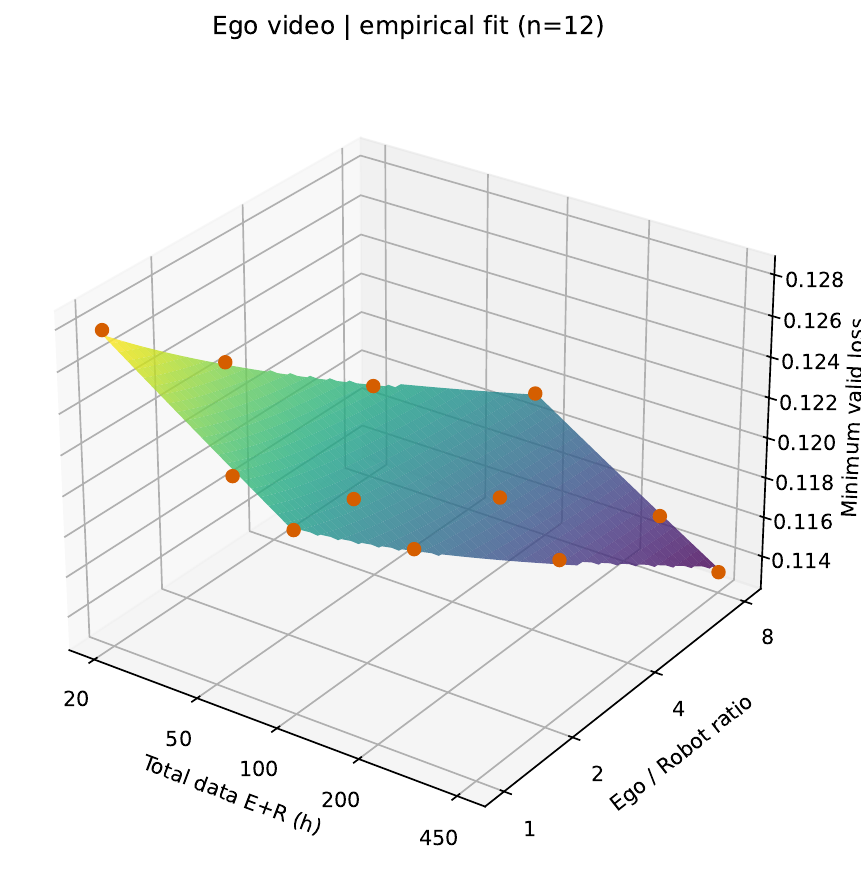}
\includegraphics[width=.49\linewidth]{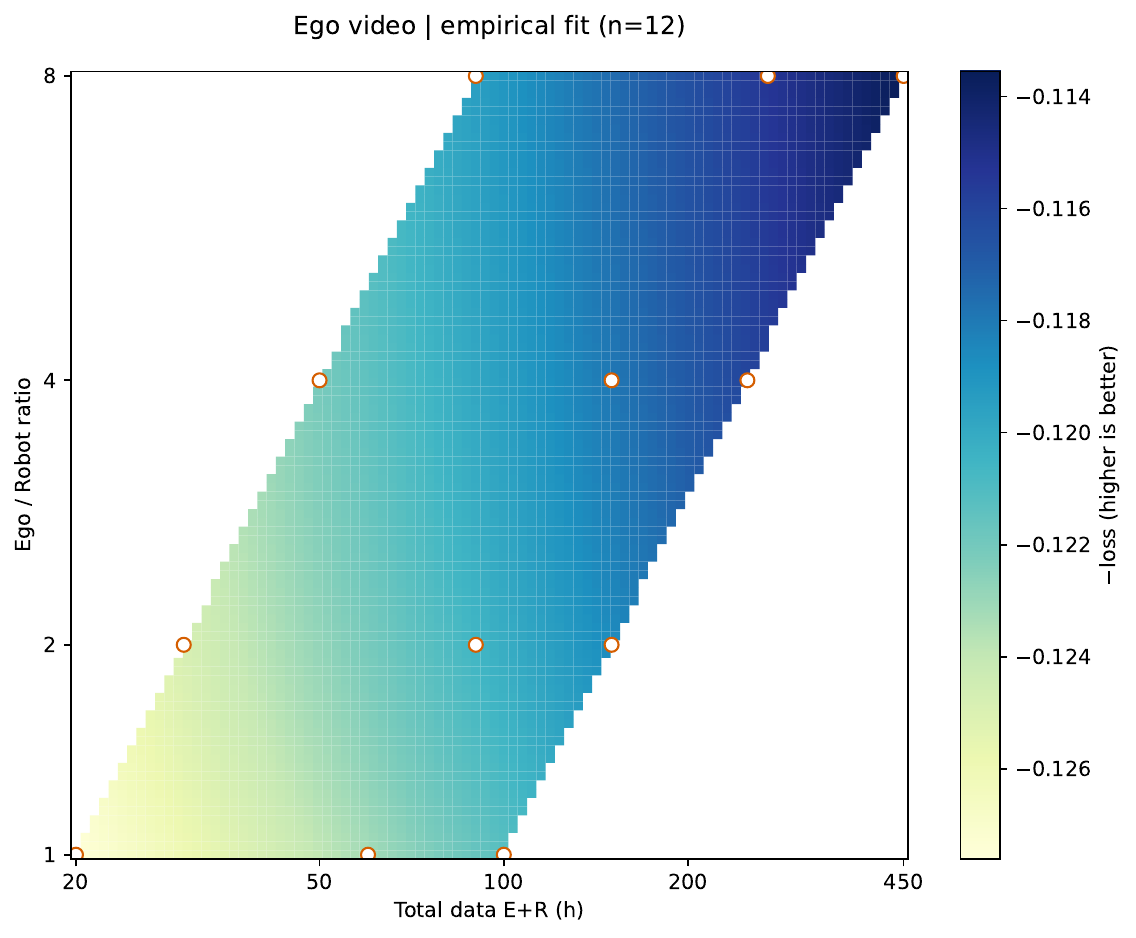}
\caption{Ego video response surface (left) and performance heatmap (right). Total data and Ego:Robot ratio use logarithmic coordinate spacing with original-value ticks. Heatmap darkness encodes lower loss. Dots mark measured settings; surfaces are restricted to the observed design hull.}\end{figure}
\begin{figure}[!htbp]\centering
\includegraphics[width=.49\linewidth]{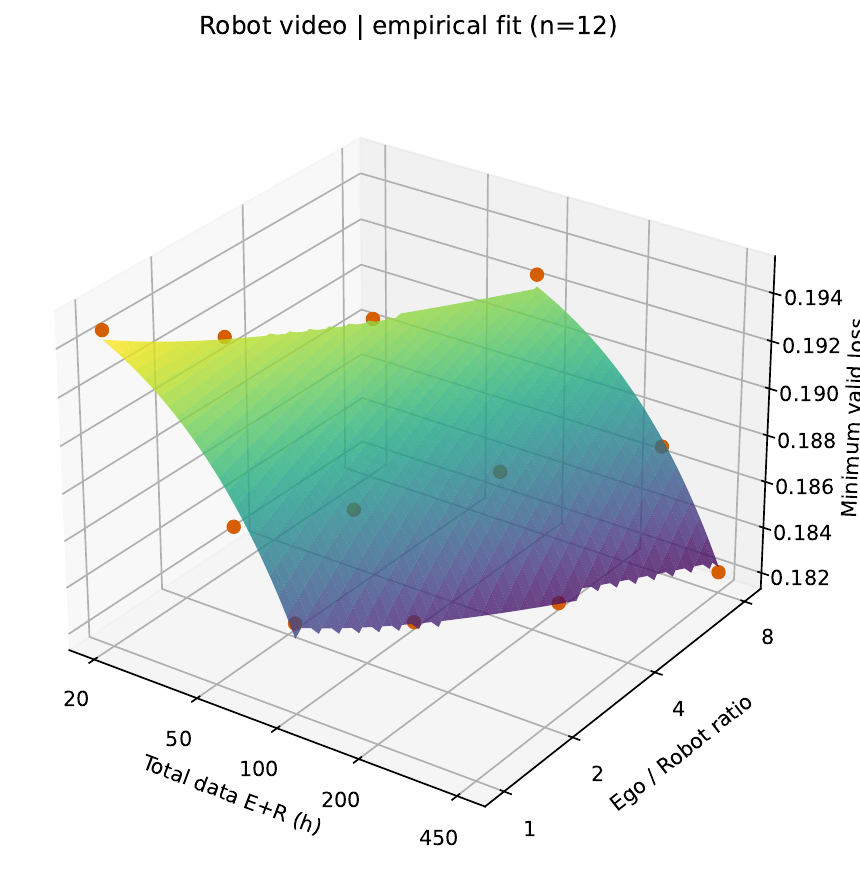}
\includegraphics[width=.49\linewidth]{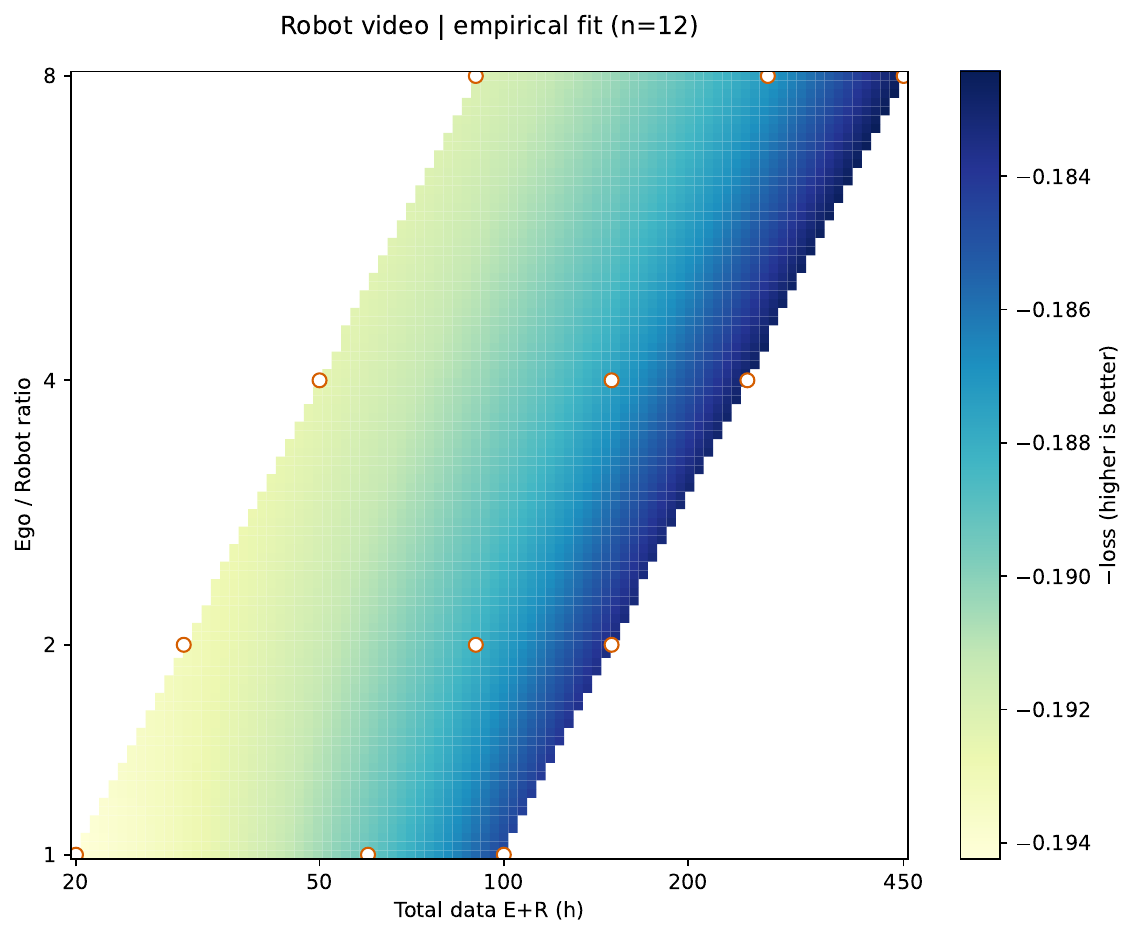}
\caption{Robot video response surface (left) and performance heatmap (right). Total data and Ego:Robot ratio use logarithmic coordinate spacing with original-value ticks. Heatmap darkness encodes lower loss. Dots mark measured settings; surfaces are restricted to the observed design hull.}\end{figure}
\begin{figure}[!htbp]\centering
\includegraphics[width=.49\linewidth]{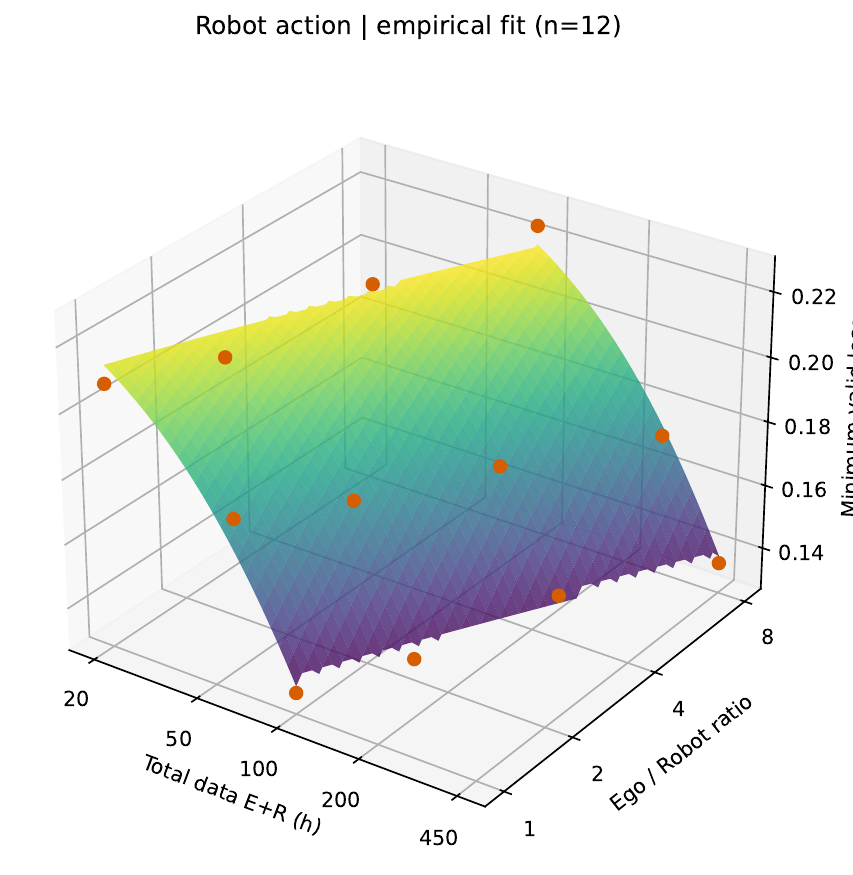}
\includegraphics[width=.49\linewidth]{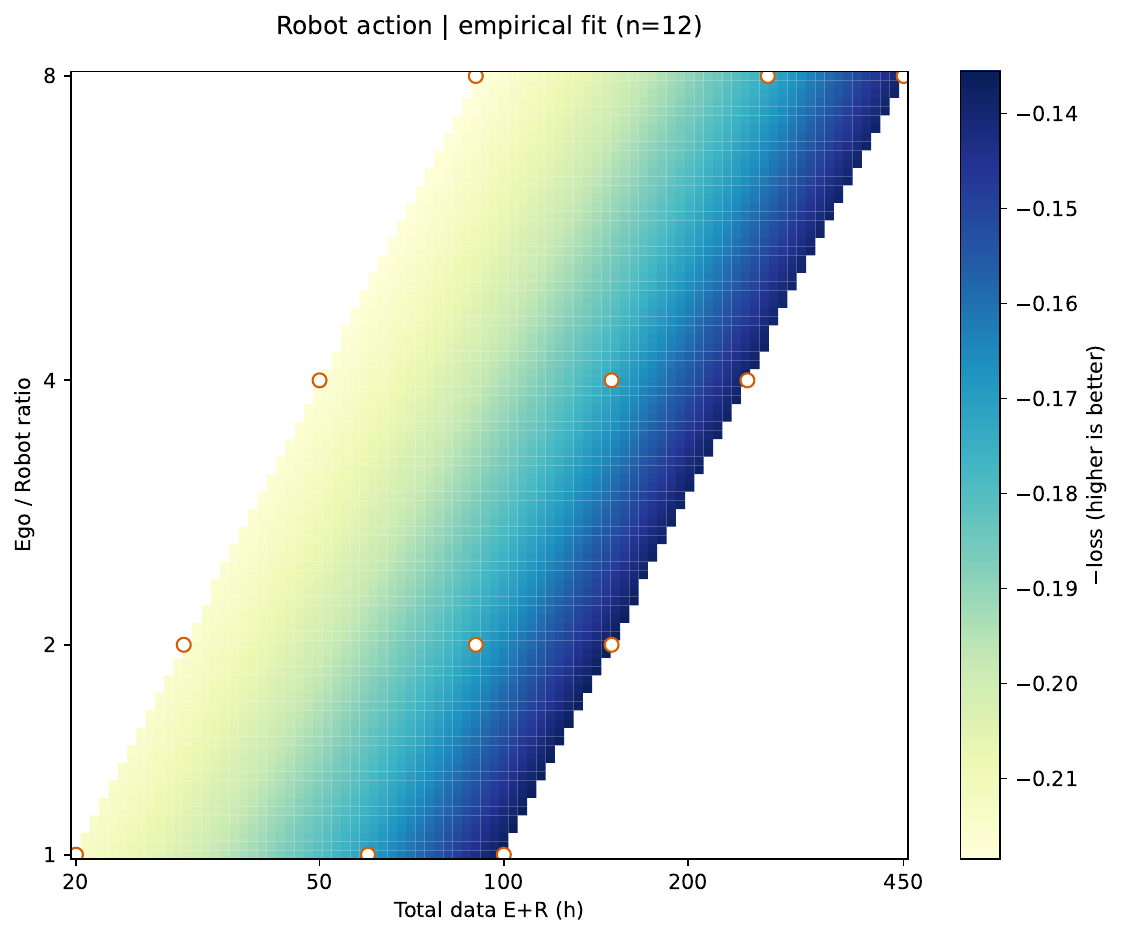}
\caption{Robot action response surface (left) and performance heatmap (right). Total data and Ego:Robot ratio use logarithmic coordinate spacing with original-value ticks. Heatmap darkness encodes lower loss. Dots mark measured settings; surfaces are restricted to the observed design hull.}\end{figure}

\FloatBarrier
\subsection{Descent directions for the 16-configuration fit}
\begin{figure}[H]
\centering
\includegraphics[width=\linewidth]{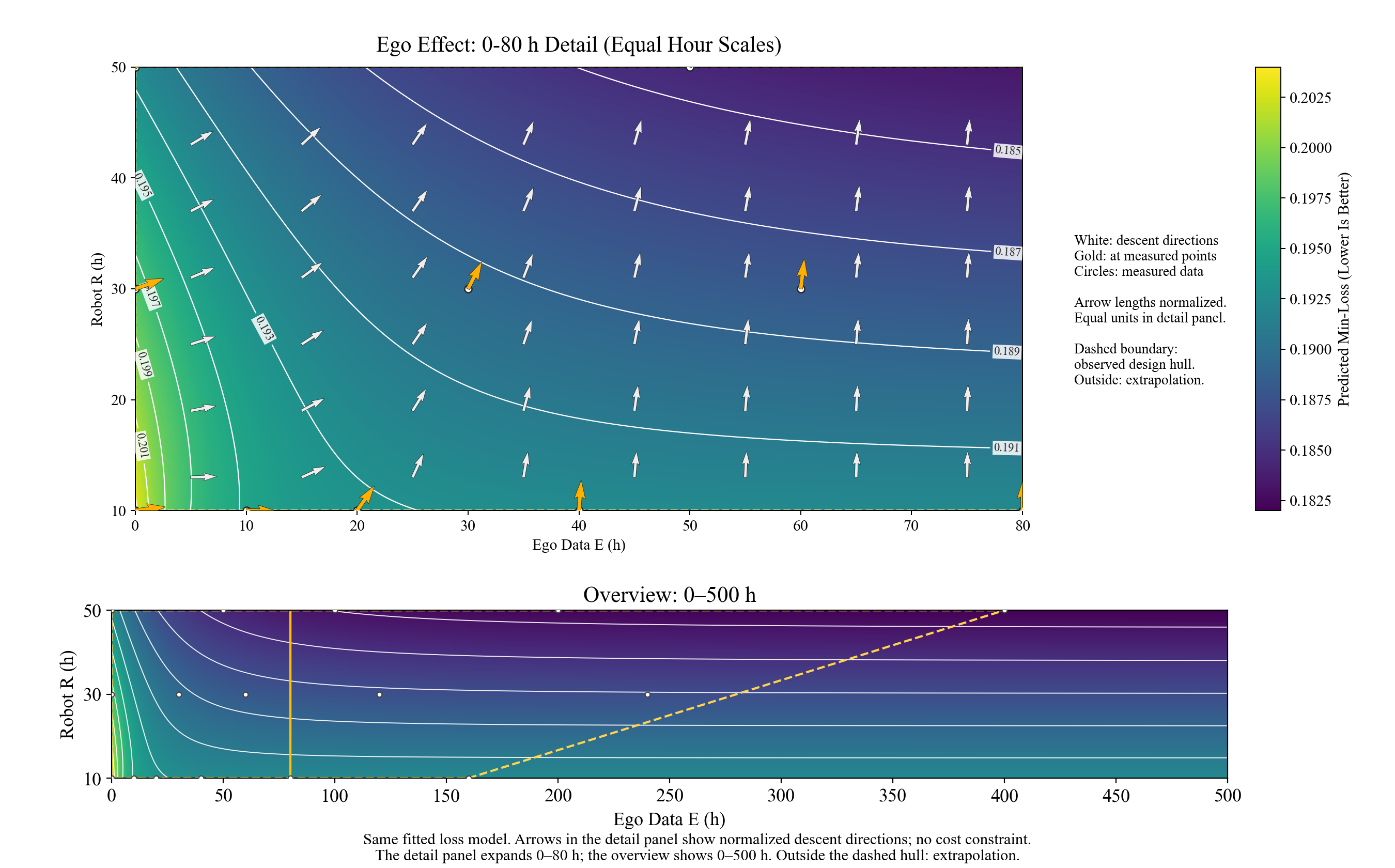}
\caption{\textbf{Robot-video loss surface and descent directions.} Colors and white contours show predictions from the model in Fig.~\ref{fig:ratio_surface_3d}. Top: detail over 0--80 Ego hours, with equal hour scales on both axes. Bottom: overview over 0--500 Ego hours. White arrows show normalized negative-gradient directions in $(E,R)$ hours; gold arrows highlight directions at observed configurations (circles). Arrow lengths do not encode gradient magnitude, and no cost constraint is imposed. The dashed gold boundary marks the observed design hull; predictions outside it are extrapolations.}
\label{fig:ratio_loss_contours}
\end{figure}

\FloatBarrier
\subsection{Complementary Robot video fits}
\begin{figure}[H]
\centering
\includegraphics[width=.55\linewidth]{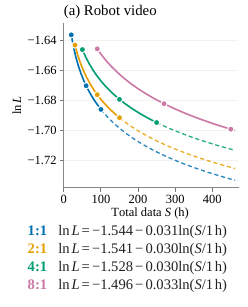}
\caption{\textbf{Fixed-composition scaling of minimum Robot video validation loss.} Colors denote $E:R$. The three points per series are fitted values at 10, 30, and 50 Robot hours. Solid curves show fits over the observed ranges, and dashed curves extend those fits beyond the measured budgets.}
\label{fig:ratio_scaling_video_appendix}
\end{figure}

\begin{figure}[H]
\centering
\includegraphics[width=\linewidth]{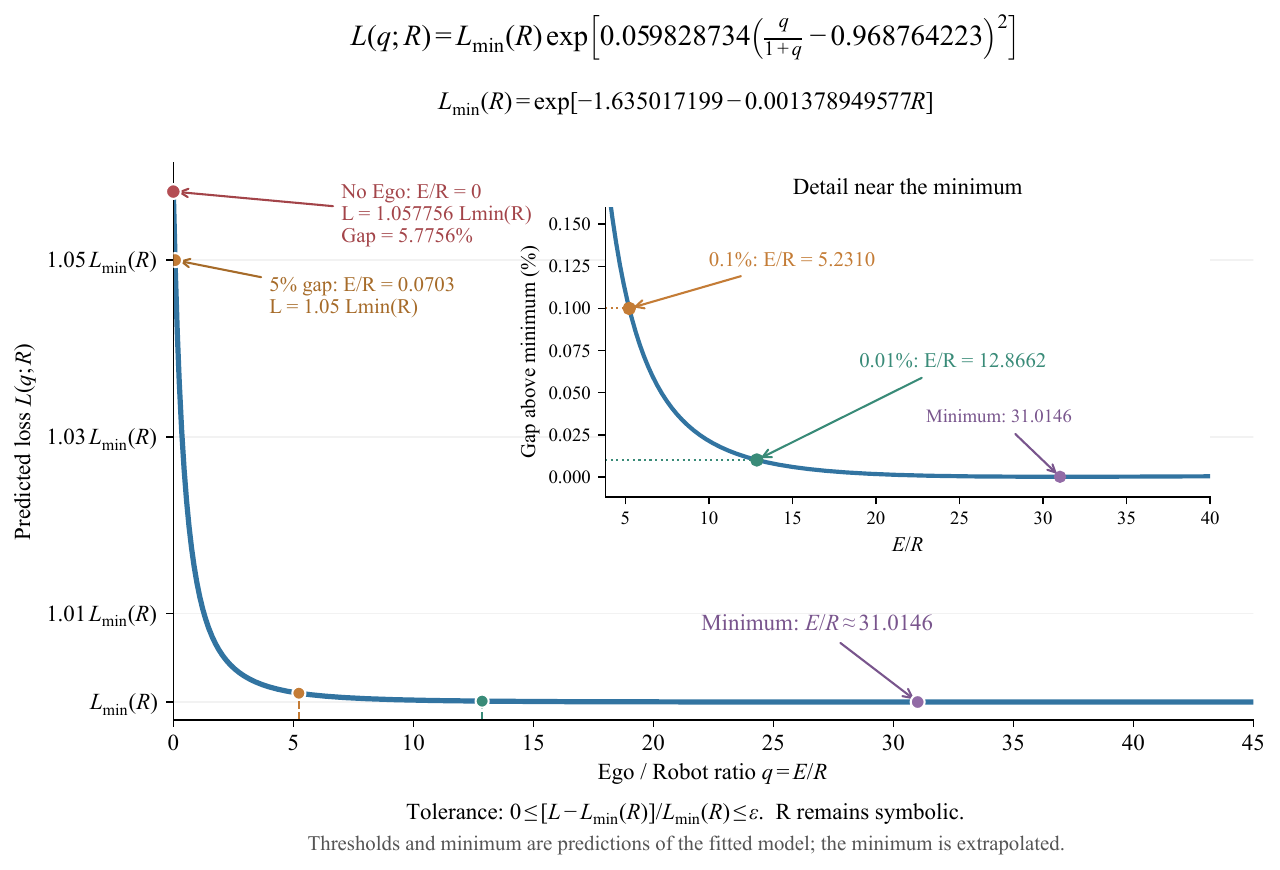}
\caption{\textbf{Symbolic fixed-$R$ response and relative-loss thresholds.} The horizontal axis is $q=E/R$; vertical ticks express loss in multiples of $\widehat L_{\min}(R)$, retaining $R$ as a parameter. Markers identify the no-Ego baseline, $1.05\widehat L_{\min}(R)$, the $0.1\%$ and $0.01\%$ tolerance thresholds, and the model minimum. The inset expands the nearly flat region. Tolerances are gaps above the fitted minimum, not confidence intervals; the minimum at $q\approx31.01$ is extrapolated.}
\label{fig:ratio_symbolic_tolerance}
\end{figure}

\FloatBarrier
\section{Pretraining order diagnostics}
\label{app:order_training}

\subsection{Pretraining losses}

\begin{figure}[!htbp]
\centering
\includegraphics[width=\linewidth]{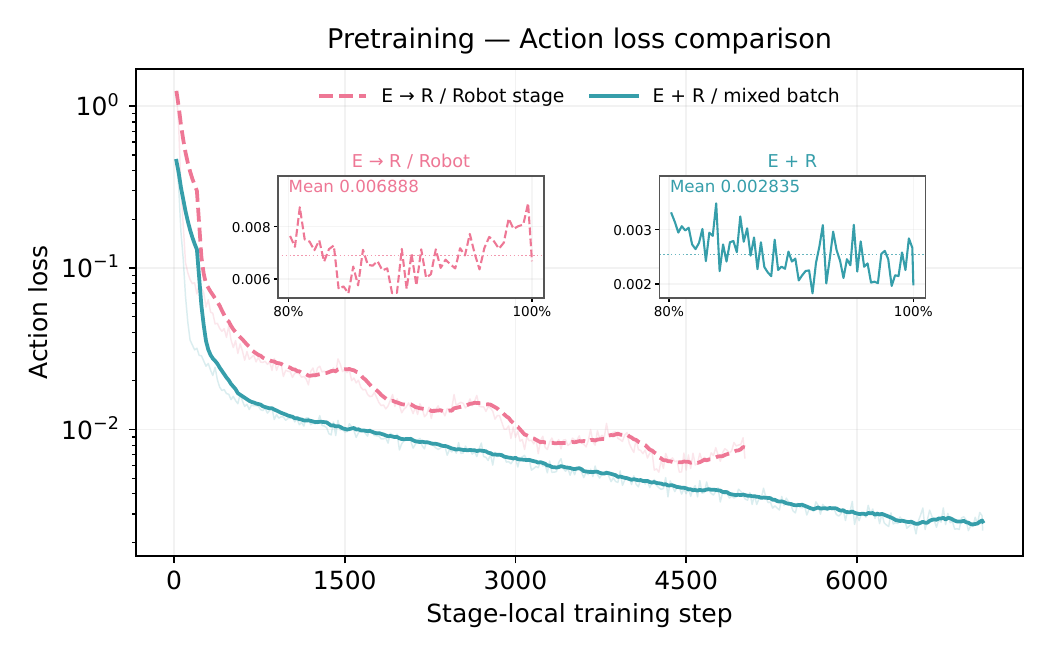}
\par\vspace{1mm}
\includegraphics[width=\linewidth]{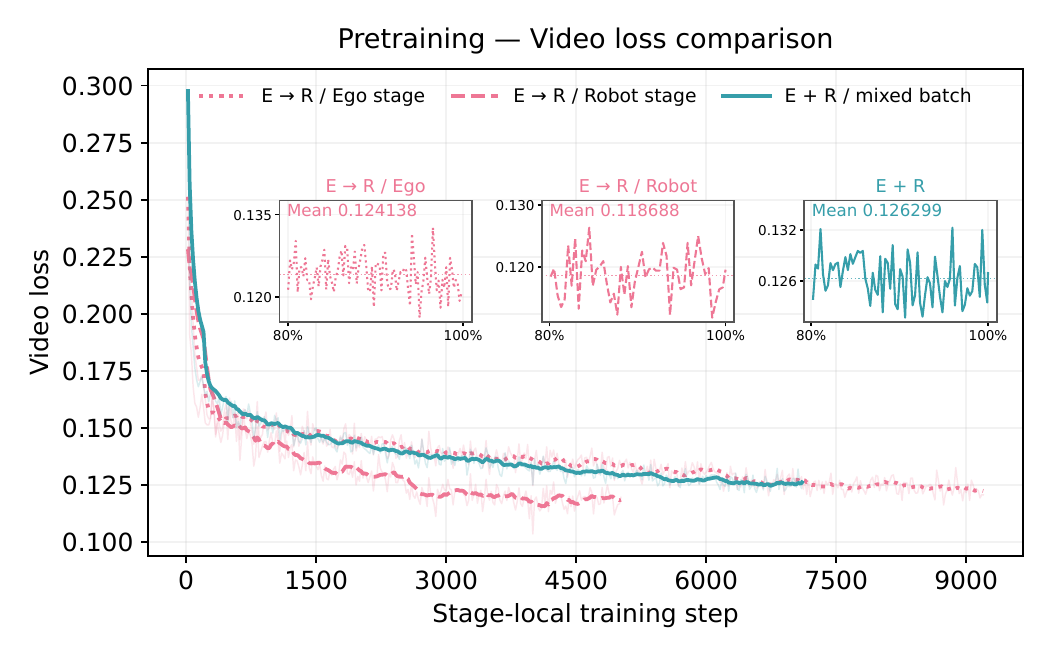}
\caption{Pretraining order diagnostics. Top: action loss, with two insets showing each recipe's final 20\% of each stage's step range. Bottom: video loss, with three insets for sequential Ego, sequential Robot, and joint training. Pink denotes sequential stages; teal denotes joint mixed-domain batches. Pale main curves are raw losses and bold curves are ten-observation trailing means; insets show raw losses and their arithmetic means over the final 20\% of each stage; dotted horizontal lines mark these means. Main horizontal axes use stage-local steps; inset endpoints denote 80\% and 100\% of each stage. Batch sizes and action configurations differ.}
\label{fig:order_pretraining}
\end{figure}

Figure~\ref{fig:order_pretraining} compares stage-local pretraining losses for the sequential and joint recipes in Section~\ref{sec:pretraining_order}. Sequential stages are measured within their own domains, whereas joint losses aggregate mixed-domain batches; batch sizes and action configurations differ between the two setups.

\subsection{Downstream SFT losses}

\begin{figure}[!htbp]
\centering
\includegraphics[width=\linewidth]{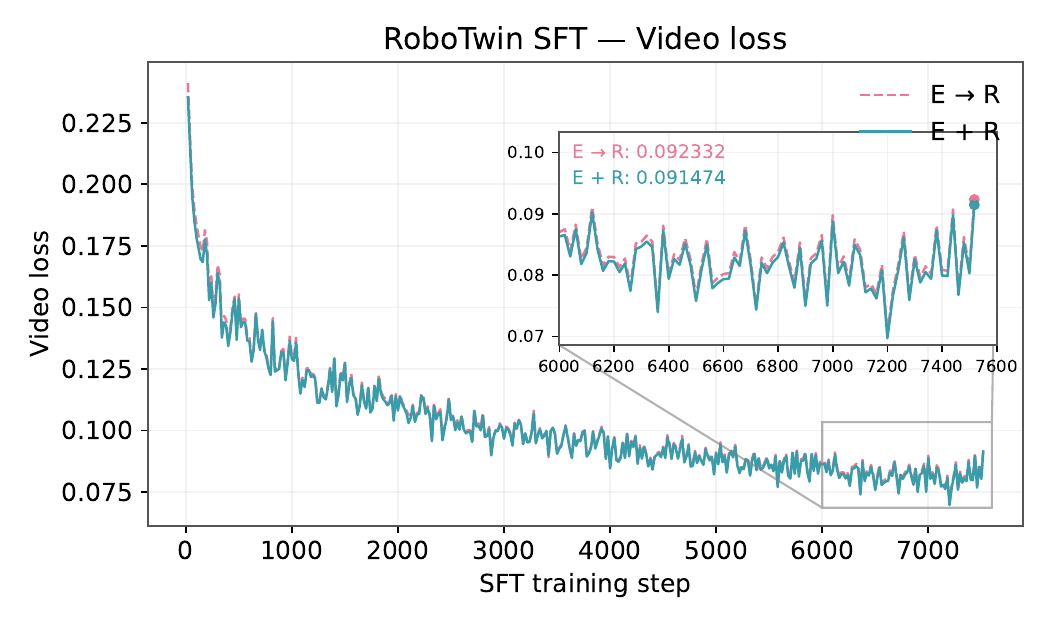}
\par\vspace{1mm}
\includegraphics[width=\linewidth]{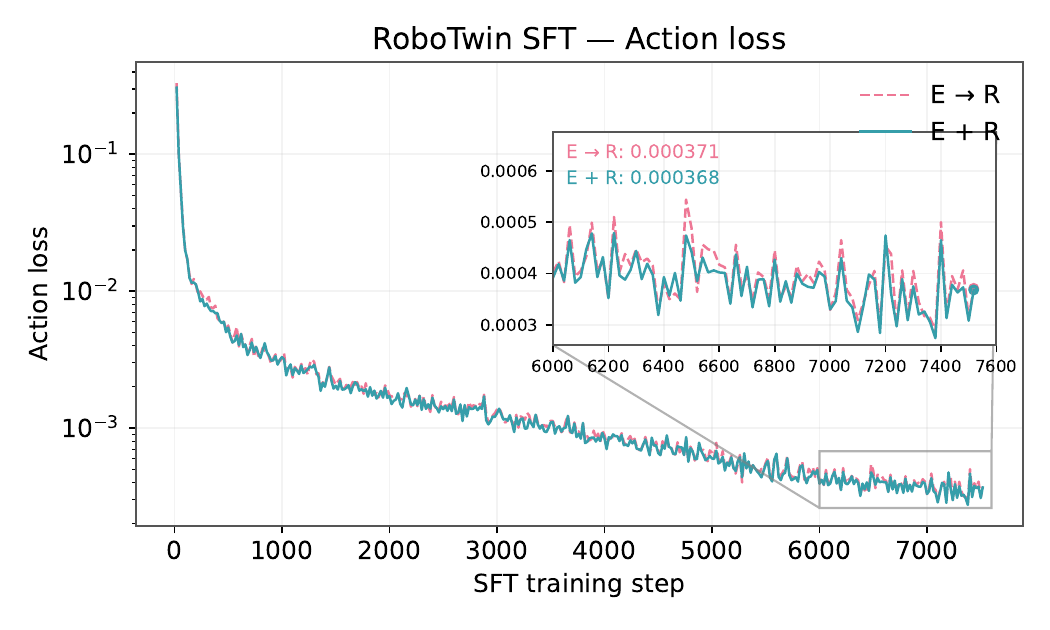}
\caption{RoboTwin SFT after sequential and joint pretraining. Top: video loss; bottom: action loss. Pink dashed curves denote $E\!\rightarrow\!R$; teal solid curves denote $E\!+\!R$. Insets enlarge steps 6,000--7,518 and label the final raw losses. All curves show logged values without smoothing; the main action axis is logarithmic and its inset is linear.}
\label{fig:order_sft}
\end{figure}

Figure~\ref{fig:order_sft} compares RoboTwin SFT following the two pretraining recipes in Section~\ref{sec:pretraining_order}. Both runs use 16 GPUs, a global batch of 1,024 and 7,518 steps. At the final step, video loss is 0.092332 for sequential initialization and 0.091474 for joint initialization; action loss is 0.000371 and 0.000368, respectively. These are single-run training diagnostics; downstream success is reported in Table~\ref{tab:pretraining_order}.

\FloatBarrier
\section{Action coordinates and Ego supervision: protocols and diagnostics}
\label{app:action_supervision}

\subsection{Training and evaluation settings}

Section~\ref{sec:ego_action} uses downstream RoboTwin success as the primary outcome. Table~\ref{tab:ego_action_weights} contains four sequential Camera-weight recipes, a sequential Base reference, and a joint Camera recipe, each with nominal budgets of 100 hours of Ego data and 20 hours of Robot data. The following loss and gradient diagnostics supplement these policy evaluations.

For the sequential Camera sweep, the pretraining learning rate is $10^{-4}$; 32 GPUs each process a batch of 64, giving a global batch of 2,048. The Robot action weight is 1 for every recipe. The common pretraining seed is 42. All four Camera SFT configurations specify 3,759 steps, a per-GPU batch of 32, and a learning rate of $10^{-4}$. Each RoboTwin evaluation mode contains 50 tasks with 50 episodes per task, so pooled SR also equals the mean task SR. The Camera sweep's successful-episode counts are 2,155, 2,205, 2,153, and 2,177 in Clean and 701, 781, 708, and 790 in Randomized, ordered by $\lambda_E=0,0.1,0.5,1$.

The Base reference uses $\lambda_E=0$ and native base-frame Robot end-effector targets; the Camera recipes express Ego and Robot end-effector actions using the camera-coordinate convention. The completed Base evaluation contains 2,168 Clean and 678 Randomized successes out of 2,500 trials per mode (86.72\% and 27.12\%). The frame contrast at $\lambda_E=0$ evaluates coordinate recipes without active Ego-action supervision. It supports the observed Randomized improvement but does not independently test the mechanism of aligning supervised human and robot actions.

Each setting uses one training run. All six evaluations share task identities and trial counts; saved episode seeds and instruction texts are not identical across recipes. The zero-supervision and $\lambda_E=0.1$ runs have identical pretraining window counts: 9,004,279 Ego and 2,078,231 Robot. Each checkpoint retains its original action-normalization statistics. Between these two recipes, the 20D EEF normalization quantiles differ by up to approximately 0.207 for the first percentile and 0.140 for the 99th percentile.

The SFT configuration audit confirms the common step count, batch size, learning rate, and project seed, but does not establish identical runtime inputs. The zero-weight and 0.1 configurations allow environment overrides of data and normalization paths; the 0.5 and 1 configurations explicitly name camera-frame normalization statistics and omit the dataloader-seed field present in the earlier pair. Together with the pretraining normalization difference, these details prevent treating the sweep as an isolated intervention on weight. A controlled follow-up should fix normalization, resolve runtime data and seed settings, and repeat training seeds.

The joint $E\!+\!R$ Camera recipe at $\lambda_E=0.5$ achieves 87.12\% Clean and 28.84\% Randomized success (2,178 and 721 successes). It is separated from the sequential rows in Table~\ref{tab:ego_action_weights} because it changes training order. Its 100/20-hour budget also differs from the 100/50-hour order comparison in Section~\ref{sec:pretraining_order}. The Base and joint evaluations each adapt the final pretrained model for 3,759 SFT steps and use 50 tasks with 50 unseen-instruction trials per mode, as in the Camera sweep.

\begin{table*}[!t]
\centering
\small
\setlength{\tabcolsep}{4pt}
\caption{Final-checkpoint gradients on shared Video DiT parameters over 100 episodes per stage. Entries report mean $\pm$ SD [95\% bootstrap CI]. Ego weight identifies each recipe; the Robot action weight is 1 throughout.}
\label{tab:ego_action_gradients}
\begin{tabular}{lcccc}
\toprule
Stage & Ego weight & Cosine $c$ & Weighted norm ratio $r$ & Conflict (\%) \\
\midrule
Ego & 0 & $0.0047\pm0.0533$ [$-0.0055$, $0.0148$] & $0.00\pm0.00$ [$0.00$, $0.00$] & $43.0\pm38.3$ [$35.5$, $50.0$] \\
 & 0.1 & $0.0230\pm0.0578$ [$0.0121$, $0.0351$] & $2.63\pm11.53$ [$1.18$, $5.08$] & $38.5\pm33.2$ [$32.0$, $45.5$] \\
 & 0.5 & $0.0297\pm0.0703$ [$0.0173$, $0.0438$] & $8.43\pm12.63$ [$6.17$, $10.97$] & $37.5\pm35.8$ [$30.5$, $44.5$] \\
 & 1.0 & $0.0297\pm0.0592$ [$0.0183$, $0.0415$] & $15.37\pm23.64$ [$11.11$, $20.37$] & $35.5\pm36.4$ [$28.5$, $43.0$] \\
\midrule
Robot & 0 & $0.0697\pm0.1182$ [$0.0472$, $0.0947$] & $9.11\pm24.81$ [$5.22$, $14.77$] & $34.5\pm38.1$ [$26.5$, $42.0$] \\
 & 0.1 & $0.0658\pm0.1177$ [$0.0442$, $0.0902$] & $6.70\pm15.01$ [$4.30$, $9.98$] & $38.5\pm40.7$ [$31.0$, $46.5$] \\
 & 0.5 & $0.0649\pm0.1252$ [$0.0420$, $0.0903$] & $6.99\pm14.54$ [$4.44$, $10.13$] & $35.0\pm36.6$ [$28.0$, $42.0$] \\
 & 1.0 & $0.0589\pm0.1061$ [$0.0388$, $0.0804$] & $6.12\pm12.86$ [$3.95$, $8.84$] & $42.5\pm36.5$ [$35.0$, $50.0$] \\
\bottomrule
\end{tabular}
\end{table*}

\subsection{Training-loss logging and offline validation protocol}

Figures~\ref{fig:ego_action_supervision} and~\ref{fig:ego_action_validation} in Section~\ref{sec:ego_action} report the Robot-stage training and validation losses. Training losses are logged every 20 steps, including the final step; curves connect raw logged points without smoothing. The insets show the final 20\% of the training step range.

The original offline comparison uses the same 100 held-out Robot episodes for the final step-1,015 checkpoints at $\lambda_E=0$ and 0.1. Each episode averages 20 complete windows and 16 noise/timestep samples per window, with seed 42 and equal episode weighting. On each recipe's normalization scale, the 0.1 recipe has relative reductions of 15.91\% in action loss and 0.73\% in video loss. The weight-1 evaluation also covers 100 episodes but uses Robot step 1,000. Each recipe has only one evaluated Robot checkpoint and retains its original action normalization. These protocol differences limit attribution of the observed loss differences to the Ego-action weight alone.

\subsection{Supplementary gradient probe and aggregation}

For the four sequential Camera recipes, we evaluate the final Ego checkpoint at step 4,397 and the final Robot checkpoint at step 1,015. Each stage uses 100 fixed held-out episodes, one complete window per episode, and two fixed noise/timestep samples per window, yielding 200 probes per stage and weight. Windows contain 33 temporal steps with video stride 4; batch size is 1 and seed is 42. Episodes, windows, and noise seeds are matched across the four recipes. Probes perform forward and backward passes without updating parameters. This protocol differs from the offline-loss evaluation above, which uses 20 windows and 16 noise/timestep samples per window.

Figure~\ref{fig:ego_action_gradient_steps} extends the same probe to Ego steps 1,000, 2,000, 3,000, and 4,000 and Robot step 1,000, reusing the final-checkpoint measurements. The same 801 shared Video parameter tensors, episodes, windows, and noise seeds are used throughout. Each plotted point first averages valid noise-level cosines within each episode and then averages across episodes; lines connect only the evaluated checkpoints.

Let $\theta_S$ denote the fixed set of shared Video DiT parameters used in the comparison. This set is the intersection, across all four recipes, of parameter tensors receiving nonzero gradients from both objectives in at least one probe. For each probe, we compute the unweighted gradients
\begin{equation}
g_v=\nabla_{\theta_S}\mathcal{L}_{\mathrm{video}},
\qquad
g_a=\nabla_{\theta_S}\mathcal{L}_{\mathrm{action}},
\end{equation}
and summarize their alignment and relative scale as
\begin{equation}
c=\frac{g_v^\top g_a}{\lVert g_v\rVert_2\lVert g_a\rVert_2},
\qquad
r=\frac{\lambda_s\lVert g_a\rVert_2}{\lVert g_v\rVert_2},
\end{equation}
where $\lambda_s=\lambda_E$ in Ego and $\lambda_s=1$ in Robot. Undefined zero-norm quantities are excluded. Conflict is the indicator $\mathbf{1}[c<0]$. We first average valid noise-level measurements within each episode, then report means, standard deviations, and 95\% bootstrap confidence intervals across episodes. The reported ratio averages sample-level ratios, and the conflict rate averages episode-level conflict fractions, expressed as a percentage.

Table~\ref{tab:ego_action_gradients} shows small average cosines alongside sample-level conflicts. The norm ratios vary substantially across episodes; for example, the Ego ratio at $\lambda_E=0.1$ has mean 2.63, SD 11.53, and CI [1.18, 5.08]. The larger mean ratios at 0.5 and 1 indicate a stronger relative action gradient. At $\lambda_E=0.5$, the Ego cosine matches that at 1 to the reported precision, while the Robot conflict rate is lower than at 0.1 or 1. Gradient strength and directional conflict therefore describe distinct aspects of the supervision balance.

The bootstrap intervals describe variation across validation episodes at a fixed checkpoint, not uncertainty across training seeds or a test of differences between recipes. A mean of sample-level norm ratios differs from the ratio of batch-averaged gradient norms; likewise, a small average cosine does not establish per-sample orthogonality or independence of the objectives.

For the zero-weight Ego checkpoint, the diagnostic action targets use the supervised recipes' statistics; the weighted ratio is zero. The zero-weight recipe's Robot statistics retain their checkpoint-specific values. All measurements describe raw gradients at the final checkpoints, before optimizer preconditioning and clipping. They neither reconstruct historical training gradients nor measure the objectives' contributions to actual optimizer updates.
\FloatBarrier

\end{document}